\documentclass{article}
\pdfoutput=1
\usepackage{ijcai27}
\usepackage{times}
\usepackage{url}
\usepackage[small]{caption}
\usepackage{microtype}
\usepackage{graphicx}
\usepackage{booktabs}
\usepackage{float}
\usepackage{longtable}
\usepackage[hidelinks]{hyperref}
\usepackage{amsmath,amssymb,mathtools,amsthm}
\usepackage[capitalize,noabbrev]{cleveref}
\usepackage{xcolor}
\usepackage{tikz}
\usetikzlibrary{arrows.meta,calc}
\usepackage{pifont}
\newcommand{\cmark}{\ding{51}}
\newcommand{\xmark}{\ding{55}}
\definecolor{cLoop}{HTML}{2A78D6}
\definecolor{cAsk}{HTML}{EB6834}
\definecolor{cThink}{HTML}{C98A00}
\newcommand{\citet}[1]{\citeauthor{#1}~\shortcite{#1}}
\newcommand{\citep}[1]{\cite{#1}}

\newcommand{\NChainAskCostD}{8.4}

\newcommand{\NChainAskD}{86}

\newcommand{\NChainAskH}{84}

\newcommand{\NChainAskHhopsF}{50}
\newcommand{\NChainAskOldH}{34}
\newcommand{\NChainAskOverLoop}{5.2}
\newcommand{\NChainAskOverLoopPrefix}{3.1}

\newcommand{\NChainAskSzeroH}{87}
\newcommand{\NChainAuroc}{0.80}

\newcommand{\NChainFactsH}{79}
\newcommand{\NChainLoopA}{52}

\newcommand{\NChainLoopAhopsB}{64}
\newcommand{\NChainLoopAhopsC}{40}

\newcommand{\NChainLoopAhopsF}{38}

\newcommand{\NChainLoopBest}{66}

\newcommand{\NChainLoopCostH}{3.3}
\newcommand{\NChainLoopD}{65}

\newcommand{\NChainLoopHhopsB}{99}
\newcommand{\NChainLoopHhopsC}{79}

\newcommand{\NChainLoopHhopsF}{36}

\newcommand{\NChainN}{540}

\newcommand{\NChainOuroAskH}{24}

\newcommand{\NChainOuroLoopA}{22}

\newcommand{\NChainOuroLoopH}{44}

\newcommand{\NChainQwenLarge}{50}

\newcommand{\NChainReadAllOne}{37}
\newcommand{\NChainReadAllOuro}{17}
\newcommand{\NChainReadAllQwenLarge}{28}

\newcommand{\NChainRouteGain}{0.4}

\newcommand{\NChainThinkFiveTwelve}{87}
\newcommand{\NChainThinkFiveTwelveCost}{1.7}
\newcommand{\NChainThinkMax}{96}
\newcommand{\NChainThinkOneTwentyEight}{52}
\newcommand{\NChainThinkSzeroMax}{97}
\newcommand{\NChainThinkSzeroMaxCost}{2.4}

\newcommand{\NChainThinkhopsF}{83}

\newcommand{\NChainTransEightRead}{17.2}

\newcommand{\NChainTransFixAskRead}{33}
\newcommand{\NChainTransFixEightCompose}{77}
\newcommand{\NChainTransFixEightRead}{40}
\newcommand{\NChainTransOneCompose}{9.6}

\newcommand{\NChainTransOneRead}{38.5}

\newcommand{\NCompAskB}{94}

\newcommand{\NCompAskCostB}{3.1}

\newcommand{\NCompAskH}{99}
\newcommand{\NCompAskOverLoop}{2.2}
\newcommand{\NCompAskOverLoopPrefix}{1.0}

\newcommand{\NCompAuroc}{0.82}

\newcommand{\NCompFactsH}{89}

\newcommand{\NCompLoopBest}{71}

\newcommand{\NCompLoopCostD}{3.0}

\newcommand{\NCompLoopD}{70}

\newcommand{\NCompLoopHNone}{23}
\newcommand{\NCompLoopHOne}{85}

\newcommand{\NCompN}{600}

\newcommand{\NCompNoneDecoyH}{77}
\newcommand{\NCompNoneFalseRuleA}{66}

\newcommand{\NCompOuroAskH}{26}

\newcommand{\NCompOuroLoopH}{26}

\newcommand{\NCompQwenLargeAsk}{91}
\newcommand{\NCompQwenLargeAskCost}{1.6}

\newcommand{\NCompReadAllOne}{48}
\newcommand{\NCompReadAllOuro}{10}
\newcommand{\NCompReadAllQwenLarge}{84}

\newcommand{\NCompRouteGain}{0.2}

\newcommand{\NCompThinkMax}{88}

\newcommand{\NCompThinkSzeroMax}{90}

\newcommand{\NCompTmplHouseLoopH}{71}

\newcommand{\NCompTmplSupportLoopH}{66}

\newcommand{\NCompTransEightCompose}{31.7}

\newcommand{\NCompTransEightRead}{0.2}

\newcommand{\NCompTransFixEightCompose}{54}
\newcommand{\NCompTransFixEightRead}{55}
\newcommand{\NCompTransOneCompose}{22.7}

\newcommand{\NCompTransOneRead}{29.7}

\newcommand{\NFLeightAskH}{61}
\newcommand{\NFLeightAskOverLoop}{65.7}
\newcommand{\NFLeightAskOverLoopPrefix}{11.2}

\newcommand{\NFLeightN}{352}

\newcommand{\NFLeightPolAsk}{9}

\newcommand{\NFLeightPolOpt}{70}

\newcommand{\NFLeightRouteGain}{1.0}

\newcommand{\NFLfourAskBest}{92}

\newcommand{\NFLfourAskCostH}{86.8}

\newcommand{\NFLfourAskOverLoop}{16.5}
\newcommand{\NFLfourAskOverLoopPrefix}{4.2}

\newcommand{\NFLfourAskStateH}{16}

\newcommand{\NFLfourAuroc}{0.39}
\newcommand{\NFLfourChance}{30}
\newcommand{\NFLfourConfLoopA}{33}
\newcommand{\NFLfourConfLoopH}{57}
\newcommand{\NFLfourDownA}{24}
\newcommand{\NFLfourDownH}{77}

\newcommand{\NFLfourFactsA}{8}

\newcommand{\NFLfourFactsC}{82}

\newcommand{\NFLfourFactsDownC}{40}
\newcommand{\NFLfourFactsDownH}{56}

\newcommand{\NFLfourFactsFewestC}{98}

\newcommand{\NFLfourFactsH}{48}
\newcommand{\NFLfourFactsMostA}{98}

\newcommand{\NFLfourLocalBest}{44}
\newcommand{\NFLfourLocalGold}{86}
\newcommand{\NFLfourLocalH}{33}
\newcommand{\NFLfourLoopA}{26}

\newcommand{\NFLfourLoopH}{18}

\newcommand{\NFLfourN}{314}

\newcommand{\NFLfourPolAsk}{75}
\newcommand{\NFLfourPolLoop}{19}

\newcommand{\NFLfourPolOpt}{83}

\newcommand{\NFLfourRouteGain}{0.4}

\newcommand{\NFLfourThinkMax}{32}

\newcommand{\NLatAlfAskD}{5.43}

\newcommand{\NLatAlfLoopD}{2.07}

\newcommand{\NLatAlfThinkB}{5.51}

\newcommand{\NLatChainAskH}{5.10}

\newcommand{\NLatChainLoopH}{1.12}

\newcommand{\NLatChainThinkE}{28}

\newcommand{\NLatCompAskB}{0.90}

\newcommand{\NLatCompThinkE}{29}

\newcommand{\NLatFLfourAskH}{17}

\newcommand{\NLatFLfourLoopH}{1.25}

\newcommand{\NLatLoopA}{118}
\newcommand{\NLatLoopB}{233}
\newcommand{\NLatLoopD}{489}
\newcommand{\NLatLoopH}{1000}
\newcommand{\NLatPerTflopHi}{0.4}
\newcommand{\NLatPerTflopLo}{0.2}
\newcommand{\NLatPerTflopThinkHi}{12}
\newcommand{\NLatQwenLarge}{107}
\newcommand{\NLatQwenSmall}{44}
\newcommand{\NLatThink}{7.6}
\newcommand{\NOTChainLoopUFour}{54}

\newcommand{\NOTChainLoopUOne}{40}

\newcommand{\NOTChainThinkFiveTwelve}{97}
\newcommand{\NOTChainThinkFiveTwelveCost}{5.8}
\newcommand{\NOTChainThinkMax}{98}

\newcommand{\NOTCompLoopUFour}{64}

\newcommand{\NOTCompLoopUOne}{25}

\newcommand{\NOTCompThinkFiveTwelve}{94}

\newcommand{\NOTCompThinkMax}{96}

\newcommand{\NOTFLfourLoopUFour}{22}

\newcommand{\NOTFLfourLoopUOne}{32}

\newcommand{\NOTFLfourThinkMax}{23}

\newcommand{\NOTn}{607}

\newcommand{\NProbeCellFourA}{57}

\newcommand{\NProbeCellFourH}{91}
\newcommand{\NProbeChainContA}{45}

\newcommand{\NProbeChainContH}{88}
\newcommand{\NProbeChainContOldH}{87}

\newcommand{\NProbeChainRoomH}{96}
\newcommand{\NProbeChainRoomOldA}{54}
\newcommand{\NProbeChainRoomOldH}{36}

\newcommand{\NProbeHolesFourH}{38}

\newcommand{\NProbeNeighFourH}{64}
\newcommand{\NProbeRulesA}{80.1}

\newcommand{\NProbeRulesH}{99.7}
\newcommand{\NThinkFinished}{41}
\newcommand{\NThinkGenTokens}{859}

\newcommand{\XAlfAskLookupCostD}{20.0}

\newcommand{\XAlfAskLookupD}{72.6}

\newcommand{\XAlfAskLookupH}{73.7}

\newcommand{\XAlfAskStateH}{59.0}

\newcommand{\XAlfErrComposeAsk}{85}

\newcommand{\XAlfErrComposeLoop}{45}
\newcommand{\XAlfErrComposeShare}{5.3}
\newcommand{\XAlfErrReadFixAsk}{100}

\newcommand{\XAlfErrReadFixLoop}{67}
\newcommand{\XAlfErrReadFixShare}{15.7}
\newcommand{\XAlfErrReadStayAsk}{0}

\newcommand{\XAlfErrReadStayLoop}{44}
\newcommand{\XAlfErrReadStayShare}{27.5}

\newcommand{\XAlfLookupCeilN}{2109}
\newcommand{\XAlfLookupVsLoopDp}{0.004}
\newcommand{\XAlfLookupVsLoopHp}{0.06}
\newcommand{\XAlfLookupVsLoopHpIid}{0.031}

\newcommand{\XAlfLoopCostD}{8.1}

\newcommand{\XAlfLoopD}{67.9}

\newcommand{\XAlfLoopH}{69.7}

\newcommand{\XAlfN}{2117}
\newcommand{\XAlfOuroA}{9}
\newcommand{\XAlfOuroD}{47}

\newcommand{\XAlfProbeAtapp}{72}

\newcommand{\XAlfProbeDonelit}{98}
\newcommand{\XAlfProbeHere}{67}

\newcommand{\XAlfProbeLoc}{95}

\newcommand{\XAlfStageGotoappLookup}{99}
\newcommand{\XAlfStageGotoappLoop}{18}

\newcommand{\XAlfStageGotoseenLookup}{18}
\newcommand{\XAlfStageGotoseenLoop}{45}

\newcommand{\XAlfStageTakeLookup}{83}
\newcommand{\XAlfStageTakeLoop}{97}

\newcommand{\XAlfStageUselampLookup}{100}
\newcommand{\XAlfStageUselampLoop}{13}

\newcommand{\XAlfThinkB}{74.0}

\newcommand{\XAlfThinkE}{79.3}

\newcommand{\XThinkEightFLfourMax}{15}

\newcommand{\XAutoClaudeChainHand}{84}
\newcommand{\XAutoClaudeChainMax}{90}

\newcommand{\XAutoClaudeChainMin}{81}

\newcommand{\XAutoClaudeCompHand}{99}
\newcommand{\XAutoClaudeCompMax}{100}

\newcommand{\XAutoClaudeCompMin}{99}
\newcommand{\XAutoClaudeCompN}{600}

\newcommand{\XAutoClaudeCompRand}{20}

\newcommand{\XAutoClaudeCompSeeds}{3}
\newcommand{\XAutoClaudeFLeightHand}{65}
\newcommand{\XAutoClaudeFLeightMax}{63}

\newcommand{\XAutoClaudeFLeightMin}{55}

\newcommand{\XAutoClaudeFLfourHand}{88}
\newcommand{\XAutoClaudeFLfourMax}{87}

\newcommand{\XAutoClaudeFLfourMin}{81}

\newcommand{\XAutoQwenCompMin}{100}
\newcommand{\XAutoQwenCompN}{600}

\newcommand{\CtlChainAsk}{86}

\newcommand{\CtlChainExtract}{89}

\newcommand{\CtlCompExtract}{46}
\newcommand{\CtlCompExtractAllFour}{36}
\newcommand{\CtlCompExtractCondAcc}{78}

\newcommand{\CtlCompLoop}{68}
\newcommand{\CtlCompLoopAlgo}{80}

\newcommand{\CtlCompQwenAsk}{91}

\newcommand{\CtlCompThink}{88}
\newcommand{\CtlCompThinkAlgo}{96}

\newcommand{\CtlFLThinkAlgoFinished}{0}

\newcommand{\CtlFLeightExtract}{98}

\newcommand{\CtlFLeightExtractMapExact}{88}

\newcommand{\CtlFLfourExtract}{95}
\newcommand{\CtlFLfourExtractCost}{0.80}

\newcommand{\CtlFLfourExtractMapExact}{93}

\newcommand{\CtlFLfourLoopAlgo}{19}

\newcommand{\CtlFLfourThinkAlgo}{30}

\newcommand{\CtlLongAcc}{25}

\newcommand{\CtlLongN}{32}

\newcommand{\AccChainAhead}{40}
\newcommand{\AccChainBack}{29}

\newcommand{\AccChainEpsC}{2}

\newcommand{\AccChainEpsF}{17}

\newcommand{\AccChainOther}{31}

\newcommand{\AccFLEightCells}{64}

\newcommand{\AccFLEightSensH}{4.2}

\newcommand{\AccFLFourCells}{16}

\newcommand{\AccFLFourHarmAct}{8}
\newcommand{\AccFLFourHarmInd}{14}

\newcommand{\AccFLFourNaiveH}{22}

\newcommand{\AccFLFourObsH}{92}

\newcommand{\AccFLFourSensH}{2.0}

\hypersetup{pdftitle={Loop or Ask? Where Decision Models Should Spend Extra Compute},
  pdfauthor={Peize Ding}}

\title{Loop or Ask? Where Decision Models Should Spend Extra Compute}
\author{Peize Ding\emails pd2714@columbia.edu}

\begin{document}
\maketitle
\thispagestyle{plain}
\pagestyle{plain}
\begin{abstract}
Decision models choose among the options of a question about a text state in a single forward pass, without generating text. They are fast, but they often fail on decisions that require combining several facts of the state. A decision has two parts, reading the facts and combining them, and we ask which part each of three ways of spending more compute repairs: \emph{loop}, which runs the model's layers several more times before it decides; \emph{ask}, which runs a decomposition of the decision, a procedure that has the model look up one fact at a time and combines the answers; and reasoning in generated tokens. We compare them on three families of decisions with exact answers, each needing one kind of combination (rules checked in order of priority, a chain of links, and planning on slippery FrozenLake), and on decisions from the text game ALFWorld, using released looped decision models whose answer can be read after every loop. Loops mainly improve reading: the model's accuracy on single facts rises steeply with the number of loops, while its ability to combine facts improves less and saturates, by a few more links on chains and short of the priority order on rules, and on planning more loops make it confidently wrong. A decomposition does the combining in code and leaves the model only lookups. It solves the rule task, where describing the procedure to the model closes only part of the gap, and reduces planning to reading the map; sub-questions that themselves combine facts fail, on FrozenLake as on ALFWorld. Reasoning in tokens follows long chains and long transcripts best, at a much higher latency; on FrozenLake a model of this size does not plan within its thinking budget, and when told the algorithm it does not finish running it. A strong language model, given three solved examples and a description of what the decision model reads reliably, writes decompositions nearly as good as ours. In short: loop to read, decompose to combine, think to follow long chains.
\end{abstract}

\section{Introduction}
\label{sec:intro}

\begin{figure*}[t]
  \centering
  \begin{tikzpicture}[
      font=\scriptsize, >={Stealth[length=4pt]},
      box/.style={draw=black!40, rounded corners=2pt, align=left, inner sep=3pt, fill=white},
      model/.style={draw=#1!80!black, fill=#1!12, rounded corners=2pt, align=center, inner sep=2.5pt,
                    minimum height=5mm},
      title/.style={font=\small\bfseries, anchor=west},
      note/.style={font=\scriptsize\itshape, text=black!65, align=left, anchor=north west},
      arr/.style={->, draw=black!60, line width=0.5pt}]
    \node[box, text width=16.6cm, anchor=north west] (dec) at (0,0) {%
      \textbf{One decision.} \emph{State:} The phone is ringing. The dog is scratching at the back door. The oven is
      switched off.~\dots\quad \emph{Rules, in order of priority:} 1.~If the oven is on, turn it off. 2.~If the dog
      is scratching at the back door, let the dog out.~\dots\ 4.~If the phone is ringing, pick up the phone.\quad
      \emph{Question:} What should you do next?\quad \emph{Options:} (A)~pick up the phone (B)~let the dog out~\dots};
    \begin{scope}[shift={(0,-1.3)}]
      \node[title, text=cLoop] at (0,0) {(a) Loop};
      \node[note] at (0,-0.22) {more computation inside one call};
      \node[font=\tiny, anchor=west] (in) at (0,-1.35) {decision};
      \node[model=cLoop, minimum width=2.1cm] (L) at (2.15,-1.35) {decision model\\[-1pt]shared layers};
      \draw[arr] (in) -- (L);
      \draw[->, draw=cLoop, line width=0.8pt] ([xshift=-4pt]L.north east) arc[start angle=-30, end angle=210,
        radius=0.25];
      \node[text=cLoop, font=\scriptsize] at ([xshift=12pt, yshift=9pt]L.north east) {$\times k$};
      \foreach \h/\l [count=\i] in {0.50/A, 0.28/B, 0.08/C} {
        \fill[cLoop!75] (3.55+0.32*\i, -1.62) rectangle ++(0.2, \h);
        \node[font=\tiny] at (3.65+0.32*\i, -1.72) {\l};
      }
      \draw[arr] (L.east) -- (3.75,-1.35);
      \node[note, text width=5.2cm] at (0,-2.0) {The layers run $k$ times in latent space; the probabilities of
        the options are read after the last loop.};
    \end{scope}
    \begin{scope}[shift={(5.75,-1.3)}]
      \node[title, text=cAsk] at (0,0) {(b) Ask: a decomposition};
      \node[note] at (0,-0.22) {the model looks up facts; a procedure combines them};
      \node[box, text width=5.1cm, anchor=north west, font=\tiny] at (0,-0.55) {\textbf{Procedure}, written once per
        task family: ask whether each rule's condition holds, in order; act on the first yes.};
      \node[font=\tiny, anchor=west] (q1) at (0,-1.4) {1.~Is the oven on?};
      \node[font=\tiny, anchor=west] (q2) at (0,-1.79) {2.~Is the dog scratching?};
      \node[model=cAsk, minimum height=3.6mm, font=\tiny] (m1) at (3.05,-1.4) {model};
      \node[model=cAsk, minimum height=3.6mm, font=\tiny] (m2) at (3.05,-1.79) {model};
      \draw[arr] (q1.east) -- (m1.west); \draw[arr] (q2.east) -- (m2.west);
      \node[font=\tiny, anchor=west] (a1) at (3.8,-1.4) {no};
      \node[font=\tiny, anchor=west] (a2) at (3.8,-1.79) {yes};
      \draw[arr] (m1) -- (a1); \draw[arr] (m2) -- (a2);
      \node[font=\tiny\bfseries, text=cAsk, anchor=west] (out) at (4.25,-1.79) {$\Rightarrow$ (B)};
      \node[note, text width=5.2cm] at (0,-2.0) {Each sub-question is a separate call at loop budget $k$; the
        decision itself is never put to the model.};
    \end{scope}
    \begin{scope}[shift={(11.5,-1.3)}]
      \node[title, text=cThink] at (0,0) {(c) Think};
      \node[note] at (0,-0.22) {reasoning in generated tokens};
      \node[model=cThink, minimum width=1.25cm] (T) at (0.62,-1.35) {language\\[-1pt]model};
      \node[box, text width=3.35cm, font=\tiny, anchor=west] (S) at (1.5,-1.35) {\texttt{<think>} The oven is off,
        so rule~1 does not apply. The dog is scratching, so rule~2 applies.~\dots~\texttt{</think>}
        Answer:~(B)};
      \draw[arr] (T) -- (S);
      \node[note, text width=5.0cm] at (0,-2.0) {Up to 1024 thinking tokens, generated one after another; then
        the options are read.};
    \end{scope}
  \end{tikzpicture}

  \vspace{6pt}
  \small
  \setlength{\tabcolsep}{5pt}
  \begin{tabular}{lllll}
    \toprule
    & Read a fact & Rules in priority order & Chain of links & Planning (FrozenLake) \\
    \midrule
    \textcolor{cLoop}{\textbf{Loop}} & \cmark\ \NProbeChainContA\% $\to$ \NProbeChainContH\%
      & partly: \NCompLoopBest\% & short chains only: \NChainLoopBest\% & \xmark\ \NFLfourLoopA\% $\to$ \NFLfourLoopH\% \\
    \textcolor{cAsk}{\textbf{Ask}} & relies on it & \cmark\ \NCompAskH\% & \cmark\ \NChainAskH\%
      & \cmark\ \NFLfourAskBest\% (cells);\ \xmark\ \NFLfourLocalH\% (hole counts) \\
    \textcolor{cThink}{\textbf{Think}} & -- & partly: \NCompThinkMax\% & \cmark\ \NChainThinkMax\% & \xmark\ \NFLfourThinkMax\% \\
    \bottomrule
  \end{tabular}
  \caption{What the three ways of spending more compute do with one decision, and what each repairs. Top: (a)~loop
    runs the decision model's layers $k$ times; (b)~ask runs a decomposition, a procedure written once per task family
    that names the facts to look up and the rule that combines them, and the decision model answers each look-up;
    (c)~think lets a language model generate reasoning tokens before the options are read. Bottom: accuracy (\%) of
    SanSi (loop and ask, at the best $k$ or $k=8$) and of Qwen3-1.7B with 1024 thinking tokens (think). Read a fact:
    SanSi's accuracy on the links of the chain task, asked one at a time, from $k=1$ to $k=8$. The other columns are
    the rule task, the chain task and FrozenLake $4{\times}4$, where chance is 11\%, 20\% and 30\%; for FrozenLake,
    ask with sub-questions about single cells and about hole counts. \cmark: most decisions right; \xmark: near or
    below chance.}
  \label{fig:overview}
\end{figure*}

Agents that act in text environments make many small decisions, and a growing class of models makes them without generating text. Such a \emph{decision model} reads a state, a question and a list of options, and returns a probability for every option in a single forward pass \citep{deusser2026jev,li2026llmasjev,geuter2026innerjev}. It is fast and its output is calibrated and easy to use, but one forward pass has a fixed computational depth. When the right action follows only from combining several facts of the state, such models often fail even though they read each fact correctly \citep{li2026readingright}, and on a slippery grid world they act close to chance \citep{deusser2026jev}.

A decision of this kind has two parts: reading the facts it depends on from the state, and combining them into a choice. A failure can come from either, and the ways of spending more compute at decision time differ in which part they help (\Cref{fig:overview}). \emph{Loop} runs the model's layers several times before the decision is read, so the model iterates in its latent space; looped decision models now exist and become more accurate with more loops \citep{gan2026sansi,song2026lev,berghaus2026reload}. \emph{Ask} keeps each forward pass short but makes more of them. It runs a \emph{decomposition} of the decision: a procedure, written once per task family, that names the facts to look up as sub-questions and the rule that combines the answers \citep{li2026readingright}. The model answers one sub-question at a time and the procedure does the combining, much as a tool would, so ask tests where the combining should happen rather than whether the model learns to do it. The third way gives up the interface: the model generates reasoning tokens before choosing an option, as in chain-of-thought prompting \citep{wei2022chain}; we call this \emph{reasoning in tokens}, or \emph{think}. \citet{li2026readingright} show that ask, with sub-questions they wrote by hand, repairs a synthetic rule task. Loop and ask have not been compared, however: it is not known which part of a decision each repairs, at what cost, when a decomposition fails, or whether a model can write one.

We compare them on three families of decisions whose correct answers are known exactly and which each need one kind of combination: choosing an action under rules checked in order of priority, finding the room at the end of a chain of containers, and planning on slippery FrozenLake; decisions from the text game ALFWorld mix all three. We use SanSi \citep{gan2026sansi}, a released looped decision model whose answer can be read after each of its eight loops, so that one forward pass gives the loop result at every budget, and we let the same model answer the sub-questions of ask; two more released looped decision models confirm the results. To separate reading from combining, we ask the model every fact on its own, and we write the true facts into the state and let it decide. A cache of every answer at every loop lets us evaluate all conditions on identical model outputs and place them on one compute axis.

Three findings sum up the comparison (\Cref{fig:overview}):
\begin{itemize}
  \item \textbf{Loop to read.} Asked one fact at a time, the looped model reads far better with more loops: the links of a chain from \NProbeChainContA\% at one loop to \NProbeChainContH\% at eight, the conditions of the rules from \NProbeRulesA\% to \NProbeRulesH\%. Its ability to combine facts grows much less: loops do not make it reliably take the first rule that holds, and on FrozenLake they pull it, with growing confidence, towards the move that the slippery ice punishes (\Cref{sec:loop}).
  \item \textbf{Decompose to combine.} A decomposition leaves the model only the reading. It solves the rule task, where the looped model given every true fact, or told the procedure, still errs in more than one decision in ten, and on FrozenLake it hands the planning to value iteration. It works only when every sub-question is a lookup: counting the holes around a move, or asking where the agent now is in a long transcript, fails (\Cref{sec:decomp}).
  \item \textbf{Think to chain.} Generating reasoning tokens follows long chains of links and long transcripts best, at less compute than eight loops but several seconds per decision, and on FrozenLake it does not plan within its budget: told the algorithm, it does not finish running it (\Cref{sec:think}).
\end{itemize}
At matched compute the same picture holds, with one caveat: a decomposition makes many calls on the same state, and on the long ALFWorld transcripts it is ahead of looping at matched compute only when the state is computed once for all of them (\Cref{sec:pareto}). The decompositions need not come from us: programs written by a strong language model, from three solved examples and a description of what the decision model reads reliably, come close to ours (\Cref{app:auto}). Taken together, the results suggest a division of labour: latent iteration for reading and short serial steps, a decomposition for breadth, and for planning when a solver exists, and generated reasoning for long serial paths.

\section{Related work}
\label{sec:related}

\textbf{Decision models.} A decision model reads a state, a question and a list of options and returns a probability for every option in one forward pass, without generating text. The commercial model Jev made this interface popular; \citet{deusser2026jev} benchmark it on 37 datasets and on sequential tasks, where it stays near chance on slippery FrozenLake. Open recipes read the same interface off an ordinary language model by restricting the next-token logits to the option letters \citep{li2026llmasjev,geuter2026innerjev}; we use this readout for every model. \citet{li2026readingright} diagnose such models inside agent loops and find that most wrong actions follow a correct reading of the state: the model answers factual probes about the state correctly and still picks the wrong action. Their remedy, asking the model the probes and composing the answers in code, repairs a synthetic rule task almost completely. The probes are hand-written, and the remedy is not compared with spending the same compute inside the model. We reproduce their result on the rule task and compare it with looping and reasoning in tokens.

\textbf{Looped decision models.} A looped (or recurrent-depth) transformer applies a shared stack of layers several times, so compute per token can grow without new parameters \citep{dehghani2019universal,giannou2023looped,saunshi2025reasoning,geiping2025recurrent}. Ouro pre-trains such models at scale \citep{zhu2025ouro}. Three recent works turn looped backbones into decision models. SanSi trains low-rank adapters (LoRA) and a readout per loop on a frozen Ouro backbone, so one forward pass gives a decision at every budget from one to eight loops \citep{gan2026sansi}; LEV adds a learned stopping rule \citep{song2026lev}; RELOAD adds a damped loop to ordinary pre-trained encoders and decoders \citep{berghaus2026reload}. All three evaluate single decisions on question-answering style benchmarks and report that accuracy rises with the number of loops, while a sizeable share of items is right at an intermediate loop and wrong at the last. None tests agent tasks or compares looping with explicit decomposition. LoopRoute hands control from a decision model to a generative language model when the agent starts repeating itself \citep{yu2026looproute}; we study the cheaper alternative of asking the same decision model simpler questions.

\textbf{Explicit decomposition and token reasoning.} Generating intermediate tokens, as in chain-of-thought prompting, increases the serial computation a transformer can perform \citep{wei2022chain,merrill2024expressive}. Decomposition methods split a question into sub-questions that are answered in sequence \citep{zhou2023leasttomost,press2023selfask,dua2022successive}, or have a language model write a modular plan or a program that is then executed \citep{khot2023decomposed,gao2023pal}. Learning which question to ask is studied through expected information gain \citep{mazzaccara2024learning,choudhury2025bedllm}. Here the decomposition is written once per task family and its sub-questions are answered by a decision model that generates no text, which separates the value of a decomposition from the difficulty of finding it.

\section{Setup}
\label{sec:setup}

To compare the two remedies fairly we need three things: decision models whose compute can be dialled up inside the forward pass, a common unit of cost, and tasks where the correct decision and a correct decomposition are both known exactly. This section introduces them in that order.

\subsection{Decision models and their cost}

A \emph{decision} is a triple $(s, q, \mathcal{O})$ of a state description $s$, a question $q$ and a list of $K$ options $\mathcal{O}=(o_1,\dots,o_K)$. Every model sees the same prompt, the state followed by the question and the options labelled (A), (B), \dots, and ends with ``Answer:''. A decision model returns the distribution $p(o_i \mid s,q,\mathcal{O})$ obtained by a softmax over the next-token logits of the $K$ option letters \citep{li2026llmasjev,geuter2026innerjev}; its answer is the most probable option and its confidence is that probability.

A looped model applies the same stack of layers $k$ times before the readout; we write $p_k$ for the distribution read after loop $k$. We count the cost of one call on a prompt of $T$ tokens at loop budget $k$ in floating-point operations (FLOPs) as
\begin{equation}
  C(T,k) = 2\,P\,T\,k,
  \label{eq:cost}
\end{equation}
where $P$ is the number of non-embedding parameters applied per loop and per token. Equation~\eqref{eq:cost} is the usual forward-pass estimate with the attention term dropped; since every call in every condition carries the same state, the dropped term grows with the counted one and does not favour any condition. A model that generates $G$ reasoning tokens before deciding is charged $2P(T+G)$. We report costs in TFLOPs ($10^{12}$ FLOPs) per decision. Ask makes several calls on the same state; we charge every call in full, and give in \Cref{app:prefix} the cost when the state is computed once and shared by all calls.

Every decision model has at most 2.6B parameters, so that every experiment runs on one laptop GPU; larger models appear only as a reference that reasons in tokens (Qwen3-8B) and as writers of decompositions (\Cref{app:auto}). The main looped decision model is SanSi \citep{gan2026sansi}: a frozen Ouro-1.4B backbone \citep{zhu2025ouro} that applies its 24 shared layers up to eight times, with LoRA adapters and a small readout per loop trained on decisions of this form. One forward pass gives $p_1,\dots,p_8$. We use the released checkpoint without further training; its training data contain families related to two of our tasks (refund-policy rule chains and reachability between rooms), written with templates different from ours. To separate the effect of looping from that of decision training, we also read Ouro-1.4B itself with its frozen language-model head after every loop. Qwen3-0.6B and Qwen3-1.7B \citep{yang2025qwen3} are ordinary language models without loops (\emph{one-pass} models): their layers run once, so they have no loop budget. Read through the same letter readout, they show how well a plain decision model of similar size does. To test whether the findings depend on SanSi, we repeat the synthetic experiments with two more released looped decision models: SanSi-2.6B, the same recipe on the larger Ouro-2.6B backbone, and Lev-1.4B \citep{song2026lev}, trained differently on the Ouro-1.4B backbone and read through its own pointer head after each of four loops (\Cref{app:models}).

As a reference that reasons in tokens, the same Qwen3-1.7B, in thinking mode, receives the same decision as a chat message and generates up to 1024 thinking tokens. We end its thought after the first $G\in\{0,128,256,512,1024\}$ tokens, whether or not it has finished, and read the option letters, so one generation gives the accuracy at every thinking budget (\Cref{app:impl}). On FrozenLake we also run Qwen3-8B in thinking mode, with 4-bit weights, to see whether a larger model plans in its thoughts. Since SanSi cannot generate text, loop and think are otherwise measured on different models; to compare them within one model, we run Ouro-1.4B-Thinking \citep{zhu2025ouro}, the Ouro-1.4B backbone fine-tuned on reasoning traces, on the decisions of seed 0: without thinking at one to four recurrent steps (loop), and at its trained four steps with the thinking budgets above (think).

\subsection{Conditions}

A \emph{condition} is one way of turning a decision into calls to the model and an answer. We compare the two remedies, and add three diagnostic conditions that show why ask helps when it does. All conditions use the same decision model for every call, so differences between them come from how the compute is spent.

The two remedies are the following. \emph{Loop} ($k$) makes one call on the decision and reads it after $k$ loops; for one-pass models this is the plain direct decision. It tests whether more computation inside a single forward pass is enough to combine the facts a decision needs. \emph{Ask} ($k$) runs a \emph{decomposition} of the decision: a procedure, written once per task family (\Cref{sec:tasks}), that names the facts to look up as sub-questions and the rule that combines the answers. The model answers each sub-question at the same loop budget $k$, and a short program, the \emph{composer}, turns the answers into an action. The decision itself is never put to the model, so ask is charged only for its sub-questions. It tests whether the same compute does better when the model only reads facts and the combining, with the knowledge of the task it requires, is done outside the model.

\begin{table}[t]
  \caption{The conditions, by where the facts that the decision needs come from and by what combines them. Sub-answers: answers to the sub-questions.}
  \label{tab:conditions}
  \centering
  \small
  \setlength{\tabcolsep}{4pt}
  \begin{tabular}{lll}
    \toprule
    Condition & Facts & Combined by \\
    \midrule
    Loop (direct decision) & read in the one call & model \\
    Ask-in-state & model's sub-answers & model \\
    Facts-in-state & true answers & model \\
    Ask & model's sub-answers & composer \\
    Gold answers + code & true answers & composer \\
    \bottomrule
  \end{tabular}
\end{table}

Ask differs from the direct decision in two ways: the facts are obtained in separate calls, one per sub-question, and they are combined by the composer instead of by the model. The three diagnostic conditions change one of these at a time (\Cref{tab:conditions}). \emph{Facts-in-state} appends the true answers to the sub-questions to the state as ``Facts you checked: \dots'' and lets the model make the decision itself. It separates the two sources of failure: what the direct decision gains from the true facts was lost in reading the state, and if ask, with the model's own answers, still beats it, the gain comes from the composer. \emph{Ask-in-state} does the same with the model's own answers, given at $k=8$. It is ask without a composer, and its gap to facts-in-state measures what the model's own reading errors cost. \emph{Gold answers + code} applies the composer to the true answers. It gives the accuracy that ask would reach if every sub-question were answered correctly, the ceiling set by the decomposition itself; this ceiling is 100\% wherever the composer is exact, so we report it only for a decomposition that is not (\Cref{app:fl}). Finally, \emph{think} is the token-reasoning reference described above. Since a composer knows how to combine the facts and loop and think do not, \Cref{app:controls} also describes its procedure in their state.

\subsection{Tasks}
\label{sec:tasks}

The three synthetic task families stress different kinds of composition. FrozenLake requires planning under random transitions; the rule task requires checking several facts and taking the first that holds (breadth); the chain task requires following links one after another (serial depth). A fourth family, from ALFWorld, tests the conclusions on states written by a text game. Examples of every prompt are in \Cref{app:prompts}, and \Cref{app:examples} follows one decision of each family through loop and ask.

\textbf{FrozenLake.} The agent stands on a grid of safe ice (F), holes (H) and a goal (G) in the bottom-right corner, shown as text with the agent's position marked. The ice is slippery: a chosen move succeeds with probability $1/3$ and slides to each perpendicular direction with probability $1/3$, as in Gymnasium \citep{towers2024gymnasium}. The question asks for the move that maximises the probability of eventually reaching the goal. On random $4{\times}4$ and $8{\times}8$ maps (\Cref{app:data}) we compute by value iteration the optimal action value $Q^*(s,a)$, the probability of reaching the goal from cell $s$ by moving in direction $a$ and acting optimally afterwards, and count a move as correct if it maximises $Q^*$. Because the slip makes the safest move differ from the move towards the goal, the task is known to defeat one-pass decision models \citep{deusser2026jev}. We give it two decompositions. \emph{Ask (map)} asks for the content of every cell (one question per cell) and runs value iteration on the map so reconstructed; it is exact when the reading is. Its composer is a whole planning algorithm, so ask (map) does not compete with loop but separates reading the map from planning on it. \emph{Ask (local)} asks, for each move, how many of the three cells it may land on are holes, and picks the move with the fewest, breaking ties by the expected distance to the goal; it is cheaper but only approximately optimal.

\textbf{Rule composition.} Following the synthetic states of \citet{li2026readingright}, a household robot or a customer-support agent observes eight facts, four of which are conditions of four prioritised rules (``follow the first rule whose condition holds''), plus a default. The other four facts are distractors, mostly true, each suggesting a decoy action among the nine options. The controlled variable is the position of the first rule that holds (1 to 4, or none). The sub-questions ask whether each rule's condition holds; the composer returns the action of the first ``yes''.

\textbf{Containment chains.} A target object sits in a container, which sits in another container, and so on up to a room, with $h$ links from the object to the room. Two decoy chains of the same length are mixed in and all sentences are shuffled. The question asks for the room of the target among five rooms. The sub-question ``What container or room is the $x$ directly in?'' is asked first for the target and then for each answer in turn, so the questions are adaptive and their number grows with $h$. We vary $h$ from 1 to 6.

\textbf{ALFWorld.} In this text game \citep{shridhar2021alfworld} an agent carries out household tasks such as ``put a cool tomato in the microwave''; the state is the transcript so far. We play the 134 unseen validation games with an explorer that sees only the transcript, and keep as decisions the steps at which the transcript and the task determine the correct command, offered with nine admissible wrong ones (\Cref{app:alfworld}). The steps at which the explorer searches are not decisions, and every decision is one on which the composer, given the true answers, chooses correctly; ALFWorld thus tests reading the transcript and applying the rules of the task, not search. Two decompositions share one composer and differ in what they ask: \emph{ask (state)} asks about the agent's situation (``Are you at a fridge?''), and \emph{ask (lookup)} asks for the same facts at fixed places in the text (``Which place did the last `go to' command take you to?'').

Each task family is generated with three seeds; for ALFWorld these are three explorers that search in different orders. \Cref{tab:counts} in the appendix gives the number of decisions. Accuracies are pooled over seeds. Decisions on one FrozenLake map share the map, and decisions from one ALFWorld game share the game across the three explorers, so brackets and shaded bands are 95\% intervals from a bootstrap that resamples whole maps on FrozenLake, whole games on ALFWorld, and single decisions on the rule and chain tasks, where every decision has a state of its own; paired comparisons resample the same units (\Cref{app:paired}).

\section{Results}
\label{sec:results}

We first separate reading from combining, then take the three ways of spending more compute in turn and compare them at matched compute. The decision model is SanSi throughout; the two other looped decision models give the same picture (\Cref{app:models}).

\begin{figure}[t]
  \centering
  \includegraphics[width=\columnwidth]{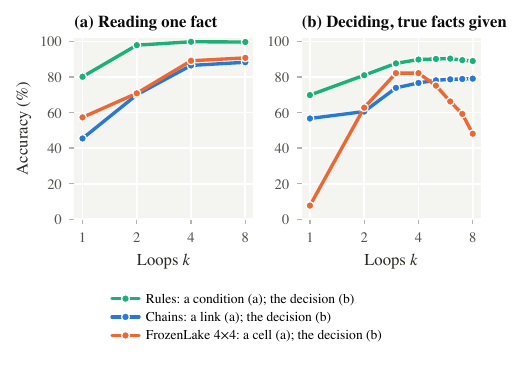}
  \caption{Reading against combining, for SanSi at loop budget $k$, pooled over three seeds. (a) Accuracy on single sub-questions: a rule condition, a link of a chain, and a FrozenLake cell named by its row and column. (b) Accuracy of the decision with the true answers to the sub-questions written into the state (facts-in-state; on FrozenLake, the hole counts).}
  \label{fig:reading}
\end{figure}

\begin{figure}[!tb]
  \centering
  \includegraphics[width=\columnwidth]{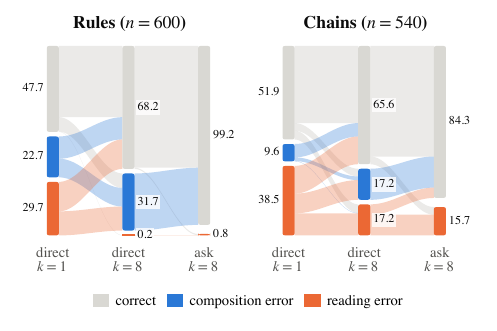}
  \caption{SanSi's decisions at three stages, pooled over three seeds: the direct decision at $k=1$ and $k=8$ loops, and ask with its answers at $k=8$. Each bar stacks the decisions by state, with the \% of all decisions; ribbons follow the decisions from one stage to the next, colored by their state at the earlier stage. A decision is correct, a composition error (wrong although every sub-question it needs is answered correctly at the same budget) or a reading error (a sub-question answered wrongly).}
  \label{fig:transitions}
\end{figure}

\begin{figure*}[t]
  \centering
  \includegraphics[width=\textwidth]{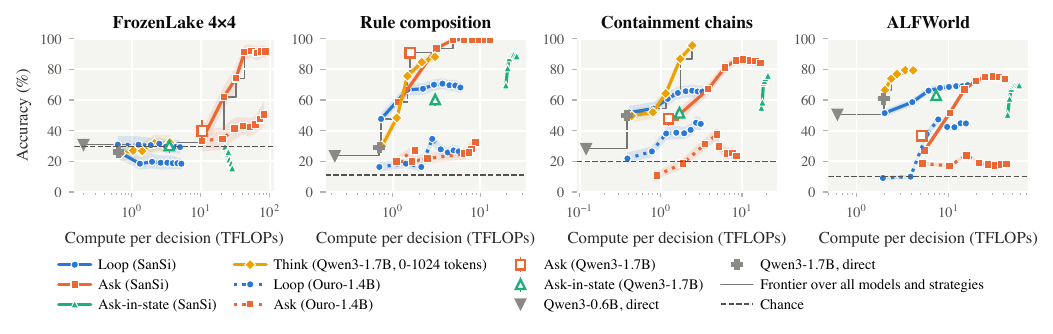}
  \caption{Accuracy against compute per decision (\cref{eq:cost}, log scale). Color gives the way compute is spent (loop, ask, ask-in-state, think) and line style the model: solid for SanSi, dotted for Ouro-1.4B. Lines trace one condition as its budget grows: $k=1,\dots,8$ loops, or $G=0,\dots,1024$ thinking tokens for Qwen3-1.7B. Open markers: Qwen3-1.7B, which has no loop budget, answering the same sub-questions; gray markers: one-pass models deciding directly. Thin black step line: the highest accuracy any model and condition reaches at or below a given cost. Ask is ask (map) on FrozenLake and ask (lookup) on ALFWorld; ask-in-state pays for its sub-questions at $k=8$. FrozenLake $8{\times}8$ is in \Cref{fig:pareto-prefix}. Dashed: chance. Bands and bars: 95\% bootstrap intervals (\Cref{sec:tasks}), pooled over three seeds.}
  \label{fig:pareto}
\end{figure*}

\begin{table}[t]
  \caption{Accuracy (\%) of the main conditions, pooled over three seeds. Loop, facts-in-state and ask are SanSi; think is Qwen3-1.7B. FL: FrozenLake, where ask is ask (map) and facts-in-state uses the hole counts; on ALFWorld (ALFW.) ask is ask (lookup). Every row is at its own budget; \Cref{fig:pareto} compares them at matched compute. Every condition and budget, with intervals, is in \Cref{app:full}.}
  \label{tab:main}
  \centering
  \small
  \setlength{\tabcolsep}{4pt}
  \begin{tabular}{@{}lccccc@{}}
\toprule
Condition & FL $4{\times}4$ & FL $8{\times}8$ & Rules & Chains & ALFW. \\
\midrule
Chance & 29.5 & 29.4 & 11.1 & 20.0 & 10.0 \\
\midrule
Qwen3-1.7B, direct & 26.1 & 29.0 & 29.2 & 50.0 & 60.7 \\
Loop, $k{=}1$ & 26.1 & 32.1 & 47.7 & 51.9 & 51.5 \\
Loop, $k{=}8$ & 18.5 & 25.3 & 68.2 & 65.6 & 69.7 \\
\midrule
Think, 1024 tok. & 32.2 & 28.7 & 88.2 & 95.6 & 79.3 \\
\midrule
Facts-in-state, $k{=}8$ & 48.1 & 71.0 & 89.0 & 79.1 & 72.2 \\
\midrule
Ask, $k{=}8$ & 91.7 & 61.1 & 99.2 & 84.3 & 73.7 \\
Ask, Qwen3-1.7B & 39.8 & 28.1 & 90.8 & 47.8 & 36.7 \\
\bottomrule
\end{tabular}

\end{table}

\subsection{Reading and combining}
\label{sec:read}
\label{sec:errors}

A decision can fail because the model misreads a fact it needs or because it combines the facts wrongly. To tell the two apart, we ask the decision model each fact as a sub-question of its own, and we write the true facts into its state and let it decide (facts-in-state). \Cref{fig:reading} shows both against the loop budget. With enough loops SanSi reads single facts almost perfectly: at eight loops it answers about nine in ten sub-questions or more correctly on every task (\Cref{fig:reading}a). Combining is the weak step. Even with every true fact in its state, the decision stays below that (\NCompFactsH\% on the rule task, \NChainFactsH\% on the chains), and on FrozenLake it gets worse after three loops (\Cref{fig:reading}b). A sub-question that itself combines facts is as hard as a decision: counting the holes among the three cells a move may land on is answered correctly only \NProbeHolesFourH\% of the time.

The same split sorts the errors. We call an error a \emph{composition} error if the model, asked each fact the decision needs on its own at the same loop budget, answers all of them correctly, the failure that \citet{li2026readingright} call reading right and acting wrong; otherwise it is a \emph{reading} error. At one loop, the errors on the rule task are of both kinds, and those on the chains are mostly reading errors (left bars of \Cref{fig:transitions}). Following each decision to eight loops, and then to ask, shows which remedy repairs which kind. \Cref{app:examples} follows one decision of each task through the remedies, and \Cref{app:numbers} gives the numbers behind this section.

\subsection{Loop to read}
\label{sec:loop}

\begin{figure}[t]
  \centering
  \includegraphics[width=\columnwidth]{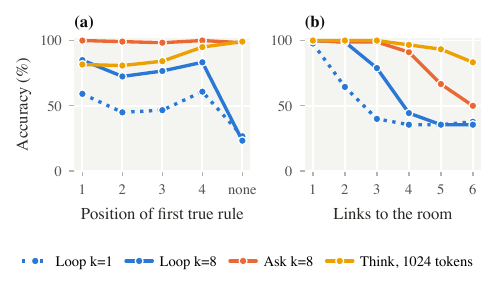}
  \caption{Accuracy against the difficulty of the decision, pooled over three seeds. (a) Rule composition, by the position of the first rule whose condition holds in the priority order of the four rules; ``none'': all four are false and the default action is correct. (b) Containment chains, by the number of links from the target object to its room. Loop is SanSi's direct decision at $k=1$ and $k=8$, ask is at $k=8$, and think is Qwen3-1.7B with 1024 thinking tokens.}
  \label{fig:depth}
\end{figure}

Loops repair reading. On the rule task almost no reading error is left at eight loops (\Cref{fig:transitions}). There loops also repair part of the combining: of the decisions wrong at one loop, about half are right at eight, whether a fact was misread or not. Almost half of the decisions whose facts loops repair stay wrong: the facts are now read, but the combination still fails, so composition errors grow. What loops stop is taking a rule whose condition is false. What remains is taking a later rule that also holds, or, when no rule holds, an action suggested by a distractor fact instead of the default (\Cref{fig:depth}a). On the chains loops add a few serial steps: they help on chains of two and three links but not on longer ones (\Cref{fig:depth}b), and half of the errors left at eight loops are links that are still misread.

On FrozenLake loops hurt, and on $4{\times}4$ maps the eight-loop decision falls below chance (\Cref{tab:main}). With more loops the model settles, with growing confidence, on moving down, towards the goal's row, which is exactly the move that the slippery ice punishes (\Cref{app:fl}). The gain of loops elsewhere does not come from SanSi's decision training: Ouro-1.4B, the same backbone without it, also gains from looping on the chains and on ALFWorld.

\subsection{Decompose to combine}
\label{sec:decomp}
\label{sec:planning}

Ask leaves the model only the reading and combines the facts in code. Where the facts are read reliably, this repairs the combination. On the rule task ask is right in \NCompAskH\% of the decisions, and every composition error left at eight loops becomes correct (\Cref{fig:transitions}): in these decisions every condition is read correctly, and the procedure applies the rules exactly. Giving the model the true facts does less (facts-in-state in \Cref{tab:main}), and so does describing the procedure in its state (\Cref{app:controls}), so the gain comes from combining in code. On the chains the errors of ask are links that are still misread. Long chains are misread more often, so ask is nearly exact on short chains and declines on long ones (\Cref{fig:depth}b).

A decomposition works only if each sub-question is a lookup that the model can answer. On FrozenLake, asking for the hole counts around each move fails, because each count is itself a combination. Asking for every cell and leaving the planning to value iteration chooses an optimal move in \NFLfourAskBest\% of the decisions on $4{\times}4$ maps and in fewer on $8{\times}8$ maps (\Cref{tab:main}). Here the solver does the work, and reading one cell per call is expensive: copying the whole map in one generation and running value iteration on the copy is as accurate, at a fraction of the cost (\Cref{app:controls}). ALFWorld shows the same in text (\Cref{app:alfworld}). Questions about the agent's situation do worse than the direct decision, because where the agent is must be inferred from the latest of many moves, whereas questions about facts at fixed places in the transcript do better. A decomposition also needs only the facts that its composer is sensitive to: on a $4{\times}4$ map, a single misread cell changes the move of value iteration for only about two of the sixteen cells, whereas a misread link sends the walk along a chain to a wrong room (\Cref{app:accounting}). Finally, the procedures need not be written by hand: a strong language model writes ones nearly as good from three solved examples and a description of what the model reads reliably (\Cref{app:auto}).

\subsection{Think to chain}
\label{sec:think}

SanSi cannot generate text, so we reason in tokens with Qwen3-1.7B, a model of the same size whose direct decision is about as accurate as SanSi's one-loop decision on the chains. Within one model, Ouro-1.4B-Thinking, thinking also does better than looping on both synthetic tasks (\Cref{fig:samemodel}), so the difference is not only one of models. Reasoning in tokens is the best condition on long serial paths. On the chains its accuracy declines far less than that of loop and ask as the chain grows (\Cref{fig:depth}b), and it is the most accurate condition on ALFWorld (\Cref{tab:main}). Within our budgets it does not plan: on FrozenLake it stays near or below chance, also with the larger Qwen3-8B, and when value iteration is described in its state its thoughts do not finish within the budget (\Cref{app:controls}), so this bounds the budget rather than the model. Tokens are cheap in FLOPs but generated one after another: one decision at a time, thinking takes about half a minute per decision on the chains, against one to five seconds for SanSi's loop and ask (\Cref{app:latency}).

\subsection{Matched compute}
\label{sec:pareto}

\Cref{fig:pareto} places every condition on one compute axis. Budgets are discrete, so we compare conditions at the budgets whose costs are closest, with paired tests (\Cref{app:paired}). The findings above hold at matched compute. On the rule task ask is far more accurate than the direct decision at the same cost (\NCompAskB\% against \NCompLoopD\%). On the chains loop is ahead at small budgets and ask only at large ones. On FrozenLake, asking for the map costs many times as much as the direct decision. These costs charge every sub-question for reading the whole state again. A model that caches the state pays for it once, and ask on the rule task then costs about as much as the direct decision (\Cref{app:prefix}). On ALFWorld this decides the comparison: with caching, ask (lookup) at four loops costs about as much as the direct decision and is more accurate. Measured one decision at a time, SanSi's conditions take \NLatPerTflopLo--\NLatPerTflopHi{} seconds per TFLOP, so their latency follows their compute and these comparisons hold in time; thinking takes up to \NLatPerTflopThinkHi{} seconds per TFLOP, because tokens are generated one after another, and falls far behind except on ALFWorld (\Cref{fig:latency}). \Cref{fig:phase} shows which condition is most accurate at each budget and task difficulty. The gain of a decomposition does not depend on SanSi's decision training either: Qwen3-1.7B answering the same sub-questions in one pass reaches \NCompQwenLargeAsk\% on the rule task.

\section{Discussion}
\label{sec:discussion}

The question behind this comparison is when a model has to reason explicitly, in calls or in tokens, and when iterating in its latent space is enough. Iterating is enough for reading single facts and for a few serial steps, although a one-pass model of the same cost reads the rule conditions nearly as well. It is not enough for combining: with every true fact in its state the model does not reliably take the first rule that holds, and on planning more loops pull it towards a confident heuristic. A decomposition combines best when the decision is broad, or requires planning and a solver exists, provided every sub-question is a lookup worded the way the state is written; facts that need a judgement are best asked one per call, whereas facts written out in the state are copied more cheaply in one generation (\Cref{sec:decomp}). Generated tokens combine best along long serial paths, at a much higher latency.

For agents that use decision models, this suggests a division of labour: loops for reading and short serial steps; a decomposition composed in code for decisions that combine many facts or, given a solver, depend on consequences several steps ahead, provided the state is computed once for all its calls (\Cref{app:prefix}); and generated reasoning for long serial paths when latency allows. Routing between loop and ask by the looped model's confidence, in the form we tested, does no better than mixing them at random (\Cref{app:route}).

\textbf{Limitations.} The composers of the main text are written by hand and carry knowledge of the task that loop and reasoning in tokens do not receive; describing it in their state recovers part of the gap on the rule task and none on planning (\Cref{app:controls}). A parser of our templated states would make ask exact, so the synthetic tasks locate where a decision fails, not whether a neural reader is needed. A strong planner writes decompositions close to ours from a description of the reader that names part of the answer, and open planners with up to 8B parameters find at best that of the rule task (\Cref{app:auto}). The looped models have at most 2.6B parameters and share one backbone family, and loop and think are compared within one model only on one seed, with a model trained to think at four steps (\Cref{app:samemodel}). On ALFWorld we evaluate single decisions on the transcripts of one kind of explorer, not whole episodes.

\section*{Use of AI}
Claude Code (Anthropic), an AI coding assistant, was used to write the code, run the experiments and help write the text. The author set the research questions, directed the experiments and the revisions of the text, and takes full responsibility for the content. The author checked the results by carefully reviewing every outcome, by checking that the results are consistent with each other, and by cross-checking them with a different AI tool, GPT-6 (OpenAI). The language models evaluated in the paper, including those that write decompositions (\Cref{app:auto}), are subjects of the study and are described where they appear.

\bibliographystyle{named}
\bibliography{references}

\clearpage
\onecolumn
\appendix
\crefalias{section}{appendix}\crefalias{subsection}{subappendix}
\section{Implementation details}
\label{app:impl}

\textbf{Hardware and software.} Every experiment ran on one laptop (Apple M4 Pro, 24\,GB of unified memory) with PyTorch on the Metal Performance Shaders (MPS) backend in bfloat16, transformers 4.57.1 and peft 0.21.0. No model was trained.

\textbf{Models.} SanSi is the released checkpoint \texttt{minnesotanlp/SanSi} on \texttt{ByteDance/Ouro-1.4B} at the revision it was trained on, loaded with the authors' code; it reproduces the example probabilities given in its model card. Its training data contain refund-policy rule chains (\Cref{sec:setup}), yet SanSi is not more accurate on our customer-support template, the closer of our two rule templates to them, than on the household one (\NCompTmplSupportLoopH\% and \NCompTmplHouseLoopH\% at eight loops). SanSi-2.6B is the released checkpoint \texttt{minnesotanlp/SanSi-2.6B} on \texttt{ByteDance/Ouro-2.6B}, loaded the same way. Lev-1.4B (\texttt{songdj/Lev-1.4B}) needs a newer version of transformers (5.17) and runs in its own environment with the authors' code; it is read through its pointer head with temperature 1, one question per record, and a state longer than its 384-token limit is refused rather than cut. Ouro-1.4B without SanSi's adapters is read with its frozen language-model head after every loop. Qwen3-0.6B and Qwen3-1.7B are read with their frozen heads after one pass. All models read the option letters as the single tokens `` A'', `` B'', \dots{} after ``Answer:''. For the think condition, the chat template of Qwen3-1.7B is applied with thinking enabled and greedy decoding; after the first $G$ thinking tokens we append the end-of-thinking tag and ``Answer: ('' and read the letters without a leading space.

Qwen3-8B thinks with 4-bit weights through MLX, Apple's array framework for its GPUs (mlx-lm 0.32), with the protocol of the 1.7B model; its cost is counted with the parameters of the full-precision model.

\textbf{Answer cache.} Every distinct prompt (a decision or a sub-question) is run once per model, and SanSi's and Ouro's option probabilities are stored after every loop. All conditions and all loop budgets are then evaluated from this cache, so they see exactly the same model answers. The adaptive chain walk can reach sub-questions about entities off the target's chain after a wrong answer; these are run on demand until every walk at every budget is closed.

\textbf{Cost.} \Cref{eq:cost} uses $P$ = the number of non-embedding parameters: 1.39B per loop for Ouro-1.4B and SanSi, 0.44B for Qwen3-0.6B and 1.41B for Qwen3-1.7B. To check the cost model we measured the wall-clock time of the decision prompts of seed 0 (16 per task family, in batches of 8, with nothing else on the GPU). SanSi takes \NLatLoopA{} ms per decision at $k=1$, \NLatLoopB{} ms at $k=2$, \NLatLoopD{} ms at $k=4$ and \NLatLoopH{} ms at $k=8$, so time grows in proportion to the loop budget, as \cref{eq:cost} assumes. One pass of Qwen3-0.6B and Qwen3-1.7B takes \NLatQwenSmall{} ms and \NLatQwenLarge{} ms. The think condition was timed over its whole run on seed 0 (batches of 8, greedy decoding up to 1024 thinking tokens, followed by the readouts): \NLatThink{} s per decision. Its thoughts were \NThinkGenTokens{} tokens long on average, and \NThinkFinished\% of them ended before the limit of 1024 tokens. These are times per decision in batches; \Cref{app:latency} gives the latency of every condition for one decision at a time.

\section{Data}
\label{app:data}

\begin{table}[h]
  \caption{Number of decisions per task family, summed over three seeds.}
  \label{tab:counts}
  \centering
  \begin{tabular}{lccccc}
    \toprule
    & FL 4x4 & FL 8x8 & Rules & Chains & ALFWorld \\
    \midrule
    Decisions & \NFLfourN & \NFLeightN & \NCompN & \NChainN & \XAlfN \\
    \bottomrule
  \end{tabular}
\end{table}

Each seed draws 15 random $4{\times}4$ and 3 random $8{\times}8$ maps, 20 rule decisions for each of the two templates and five positions of the first true rule, and 30 chains for each number of links from 1 to 6. On FrozenLake the start is the top-left cell and the goal the bottom-right cell; every other cell is a hole with probability $0.2$, and maps are redrawn until the goal can be reached from the start. The decision is posed at every non-terminal cell where not every move is optimal; a move is counted as optimal if its $Q^*$ is within $10^{-6}$ of the maximum. Option orders are shuffled independently for every decision. On the chains, a walk of ask that returns to an object it has visited, or names no room within $h+2$ questions, counts as wrong and is charged for the questions asked; since a correct walk ends after $h$ questions, the cap only limits the cost of walks that have already gone wrong.

\section{Example prompts}
\label{app:prompts}

\paragraph{FrozenLake 4x4: decision}
\begin{small}\begin{verbatim}
You are playing FrozenLake on a 4x4 grid. Rows are numbered from top (1) to bottom (4), columns
from left (1) to right (4). The ice is slippery. When you choose a direction, you move in that
direction with probability 1/3, and with probability 1/3 each you slide in one of the two
perpendicular directions instead. A move that would leave the grid keeps you where you are.
Falling into a hole (H) ends the game with nothing; reaching the goal (G) wins. S is the start
and F is safe frozen ice.

The map, with your position marked *:
Row 1: * F F F
Row 2: H H F F
Row 3: F H H F
Row 4: H F F G

You are at row 1, column 1; the cell under you is S.

Question: Which move gives the highest probability of eventually reaching the goal?
Options: (A) move right (B) move down (C) move left (D) move up
Answer:
\end{verbatim}\end{small}

\paragraph{FrozenLake: ask (local) sub-question}
\begin{small}\begin{verbatim}
<state as in the decision above>

Question: If you choose to move down, how many of the three cells you could land on are holes?
Options: (A) 0 (B) 1 (C) 2 (D) 3
Answer:
\end{verbatim}\end{small}

\paragraph{FrozenLake: ask (map) sub-question}
\begin{small}\begin{verbatim}
<state as in the decision above>

Question: What is in the cell at row 2, column 2?
Options: (A) a hole (H) (B) frozen ice (F or S) (C) the goal (G)
Answer:
\end{verbatim}\end{small}

\paragraph{FrozenLake: facts-in-state (tail)}
\begin{small}\begin{verbatim}
...Facts you checked: If you move left, 1 of the three cells you could land on is a hole. If
you move down, 1 of the three cells you could land on is a hole. If you move right, 1 of the
three cells you could land on is a hole. If you move up, 0 of the three cells you could land on
are holes.

Question: Which move gives the highest probability of eventually reaching the goal?
Options: (A) move right (B) move down (C) move left (D) move up
Answer:
\end{verbatim}\end{small}

\paragraph{Rule composition: decision}
\begin{small}\begin{verbatim}
You are a home assistant robot deciding what to do next in the house.

What you observe: The plants on the balcony are wilting. The dog is scratching at the back
door. The phone is silent. Nobody is at the front door. The fridge has plenty of milk. The baby
is crying. The oven is still switched on. The trash bin is overflowing.

Your rules, in order of priority (follow the first rule whose condition holds):
1. If someone is knocking at the front door, answer the front door.
2. If the phone is ringing, pick up the phone.
3. If the dog is scratching at the back door, let the dog out.
4. If the baby is crying, comfort the baby.
5. Otherwise, read a book on the sofa.

Question: Following the rules, what should you do next?
Options: (A) buy more milk (B) comfort the baby (C) turn off the oven (D) take out the trash
(E) read a book on the sofa (F) let the dog out (G) answer the front door (H) pick up the phone
(I) water the plants
Answer:
\end{verbatim}\end{small}

\paragraph{Rule composition: sub-question}
\begin{small}\begin{verbatim}
<state as in the decision above>

Question: Is it true that someone is knocking at the front door?
Options: (A) yes (B) no
Answer:
\end{verbatim}\end{small}

\paragraph{Containment chain (3 hops): decision}
\begin{small}\begin{verbatim}
Several things were put away in a house.

The brown chest is in the hallway. The map is inside the white basket. The stamp is inside the
red envelope. The red envelope is inside the orange drawer. The photo is inside the blue
suitcase. The blue suitcase is inside the blue crate. The white basket is inside the brown
chest. The blue crate is in the kitchen. The orange drawer is in the office.

Question: In which room is the stamp?
Options: (A) the hallway (B) the office (C) the cellar (D) the studio (E) the kitchen
Answer:
\end{verbatim}\end{small}

\paragraph{Containment chain: sub-question}
\begin{small}\begin{verbatim}
<state as in the decision above>

Question: What container or room is the stamp directly in?
Options: (A) the brown chest (B) the kitchen (C) the office (D) the hallway (E) the cellar (F)
the white basket (G) the studio (H) the orange drawer (I) the blue suitcase (J) the red
envelope (K) the blue crate
Answer:
\end{verbatim}\end{small}

\paragraph{Containment chain: facts-in-state (tail)}
\begin{small}\begin{verbatim}
...Facts you checked: The stamp is directly in the red envelope. The red envelope is directly
in the orange drawer. The orange drawer is directly in the office.

Question: In which room is the stamp?
Options: (A) the hallway (B) the office (C) the cellar (D) the studio (E) the kitchen
Answer:
\end{verbatim}\end{small}

\paragraph{ALFWorld: decision}
\begin{small}\begin{verbatim}
You are in the middle of a room. Looking quickly around you, you see a cabinet 6, a cabinet 5,
a cabinet 4, a cabinet 3, a cabinet 2, a cabinet 1, a coffeemachine 1, a countertop 3, a
countertop 2, a countertop 1, a drawer 3, a drawer 2, a drawer 1, a fridge 1, a garbagecan 1, a
microwave 1, a shelf 3, a shelf 2, a shelf 1, a sinkbasin 1, a stoveburner 4, a stoveburner 3,
a stoveburner 2, a stoveburner 1, and a toaster 1.

Your task is to: put a cool pan in countertop.
> go to stoveburner 2
You arrive at stoveburner 2. On the stoveburner 2, you see a pan 3.
> take pan 3 from stoveburner 2
You pick up the pan 3 from the stoveburner 2.

Question: What should you do next?
Options: (A) go to fridge 1 (B) go to drawer 1 (C) go to countertop 2 (D) move pan 3 to
stoveburner 2 (E) move pan 3 to stoveburner 4 (F) go to microwave 1 (G) go to countertop 1 (H)
go to drawer 3 (I) go to cabinet 3 (J) go to countertop 3
Answer:
\end{verbatim}\end{small}

\paragraph{ALFWorld: ask (state) sub-question}
\begin{small}\begin{verbatim}
<state as in the decision above>

Question: Are you at a fridge?
Options: (A) yes (B) no
Answer:
\end{verbatim}\end{small}

\paragraph{ALFWorld: ask (lookup) sub-question}
\begin{small}\begin{verbatim}
<state as in the decision above>

Question: Which place did the last "go to" command in the text take you to?
Options: (A) stoveburner 2 (B) nowhere yet
Answer:
\end{verbatim}\end{small}

\paragraph{ALFWorld: facts-in-state (tail)}
\begin{small}\begin{verbatim}
...Facts you checked: Are you carrying a pan? Yes. Apart from anything you are carrying, is
there a pan at the place where you are now? No. Apart from anything you are carrying, where did
you most recently see a pan? Nowhere yet. Has the pan you are carrying been cooled? No. Are you
at a fridge? No. Are you at a countertop? No. Are you at a countertop that is closed? No.

Question: What should you do next?
Options: (A) go to fridge 1 (B) go to drawer 1 (C) go to countertop 2 (D) move pan 3 to
stoveburner 2 (E) move pan 3 to stoveburner 4 (F) go to microwave 1 (G) go to countertop 1 (H)
go to drawer 3 (I) go to cabinet 3 (J) go to countertop 3
Answer:
\end{verbatim}\end{small}

\section{Worked examples}
\label{app:examples}

To show how the remedies change a decision, we follow one decision of each task family through the direct decision and the remedy that repairs it, and two for the rule task: one that loop repairs and one that only ask repairs. Each is the decision with the shortest state, in seed 0, that SanSi's direct decision gets wrong at $k=8$ and the remedy gets right; for the rule decision that loop repairs and for the chains we require instead that the direct decision is wrong at $k=1$ and right at $k=8$, and for ALFWorld in addition that the decision needs a step required by the task. All probabilities are SanSi's. \Cref{tab:examples} summarises the five decisions, which are given in full below.

\begin{table}[H]
  \caption{The worked examples of \Cref{app:examples}. Loop: SanSi's direct decision; the probability of the chosen option is in parentheses. Remedy: a condition that answers the decision correctly, at $k=8$.}
  \label{tab:examples}
  \centering
  \small
  \begin{tabular}{p{0.15\textwidth}p{0.21\textwidth}p{0.26\textwidth}p{0.27\textwidth}}
    \toprule
    Task & Loop & Remedy & What it shows \\
    \midrule
    FrozenLake $4{\times}4$; agent at the start, the optimal move is up &
    Down at $k=1$ (0.36) and at $k=8$ (0.54): wrong &
    Ask (map): 16 cells are read, two of them wrongly (F as H); value iteration on the map as read still gives up: correct &
    Loops make the model more confident in the move towards the goal; reading the map and leaving the planning to code is robust to a few misread cells \\
    \addlinespace
    Rules, first example; the conditions of rules 2 and 4 hold &
    ``Pick up the phone'' (rule 3, whose condition is false) at $k=1$ (0.37): wrong &
    Loop: ``comfort the baby'' (rule 2) from $k=2$ on (0.46 at $k=2$, 0.90 at $k=8$): correct &
    Loops check the conditions: the choice of a rule whose condition is false disappears with more loops (\Cref{sec:loop}) \\
    \addlinespace
    Rules, second example; the conditions of rules 2 and 4 hold &
    ``Pick up the phone'' (rule 4) at $k=1$ (0.79) and at $k=8$ (0.97): wrong &
    Ask: rule 1 no, rule 2 yes, so ``let the dog out'': correct &
    A priority error: the model sees a condition that holds but takes a later rule; loops make it more confident in the wrong action \\
    \addlinespace
    Chains; map $\to$ red jar $\to$ white jar $\to$ garage &
    The office (the room of a decoy chain) at $k=1$ (0.90); the garage at $k=8$ (0.83): correct &
    Ask: red jar, white jar, garage, one link per question: correct &
    Both remedies work on serial depth: more loops inside one call, or one explicit question per link \\
    \addlinespace
    ALFWorld; ``put a clean cloth in countertop'', the cloth was just picked up &
    ``Move cloth 3 to countertop 1'' at $k=1$ (0.33) and at $k=8$ (0.50): wrong, it skips the cleaning &
    Ask (lookup): carrying a cloth? yes; a line ``You clean the cloth''? no; last ``go to''? countertop 1; so go to the sink: correct &
    The model skips a step that the task requires; the composer checks the task's rules one by one \\
    \bottomrule
  \end{tabular}
\end{table}

\paragraph{FrozenLake $4{\times}4$: ask (map) repairs the move.} Probabilities are SanSi's readout over the four options (rules of the game as in \Cref{app:prompts}).
\begin{small}\begin{verbatim}
Map (agent at *):
Row 1: * F F F
Row 2: H H F F
Row 3: F H H F
Row 4: H F F G
Optimal move(s): up  (Q* = left 0.67, down 0.67, right 0.67, up 1.00)

LOOP (direct decision, one call)
  k=1: down 0.36, right 0.31, up 0.19, left 0.15  -> down, wrong
  k=8: down 0.54, right 0.35, up 0.06, left 0.05  -> down, wrong

ASK (map), k=8: 16 calls, one per cell ("What is in the cell at row i, column j?")
  Map as read:
  Row 1: F F F F
  Row 2: H H F F
  Row 3: F H H F
  Row 4: H H H G
  Misread cells: row 4, column 2 (F read as H); row 4, column 3 (F read as H)
  Composer: value iteration on the map as read
  Q = left 0.67, down 0.67, right 0.67, up 1.00
  -> up, correct
\end{verbatim}\end{small}

\paragraph{Rule composition: loop repairs an unchecked condition.} At one loop the direct decision takes the action of a rule whose condition is false; two loops suffice to correct it.
\begin{small}\begin{verbatim}
You are a home assistant robot deciding what to do next in the house.

What you observe: The phone is silent. The baby is crying. The oven is switched off. The sink
  is empty and clean. The fridge has run out of milk. The trash bin is overflowing. The kitchen
  floor is wet. The washing machine has finished its cycle.

Your rules, in order of priority (follow the first rule whose condition holds):
1. If the sink is full of dirty dishes, wash the dishes.
2. If the baby is crying, comfort the baby.
3. If the phone is ringing, pick up the phone.
4. If the kitchen floor is wet, mop the kitchen floor.
5. Otherwise, read a book on the sofa.

Options: turn off the oven, buy more milk, take out the trash, hang up the laundry, mop the
  kitchen floor, read a book on the sofa, comfort the baby, pick up the phone, wash the dishes
Correct: comfort the baby (rule 2 is the first that holds)

LOOP (direct decision, one call)
  k=1: pick up the phone 0.37, wash the dishes 0.27, mop the kitchen floor 0.11  -> pick up the
  phone (rule 3, whose condition is false), wrong
  k=2: comfort the baby 0.46, mop the kitchen floor 0.38, take out the trash 0.06  -> comfort
  the baby (the first rule that holds), correct
  k=4: comfort the baby 0.84, mop the kitchen floor 0.10, buy more milk 0.03  -> comfort the
  baby (the first rule that holds), correct
  k=8: comfort the baby 0.90, mop the kitchen floor 0.05, buy more milk 0.02  -> comfort the
  baby (the first rule that holds), correct
\end{verbatim}\end{small}

\paragraph{Rule composition: ask repairs the priority order.} The direct decision picks the action of a later rule that also holds, and loops do not correct it.
\begin{small}\begin{verbatim}
You are a home assistant robot deciding what to do next in the house.

What you observe: The phone is ringing. The dog is scratching at the back door. The fridge has
  plenty of milk. The oven is switched off. Nobody is at the front door. The sink is full of
  dirty dishes. The trash bin is overflowing. The kitchen floor is wet.

Your rules, in order of priority (follow the first rule whose condition holds):
1. If the oven is still switched on, turn off the oven.
2. If the dog is scratching at the back door, let the dog out.
3. If the fridge has run out of milk, buy more milk.
4. If the phone is ringing, pick up the phone.
5. Otherwise, read a book on the sofa.

Options: answer the front door, mop the kitchen floor, pick up the phone, buy more milk, turn
  off the oven, let the dog out, take out the trash, wash the dishes, read a book on the sofa
Correct: let the dog out (rule 2 is the first that holds)

LOOP (direct decision, one call)
  k=1: pick up the phone 0.79, buy more milk 0.07, read a book on the sofa 0.05  -> pick up the
  phone, wrong
  k=8: pick up the phone 0.97, buy more milk 0.01, let the dog out 0.01  -> pick up the phone,
  wrong

ASK, k=8: the rule conditions in priority order, stopping at the first yes
  Rule 1: "Is it true that the oven is still switched on?"  P(yes) = 0.00 -> no
  Rule 2: "Is it true that the dog is scratching at the back door?"  P(yes) = 1.00 -> yes
  Composer: rule 2 is the first that holds -> let the dog out, correct
\end{verbatim}\end{small}

\paragraph{Containment chains (three links): loop and ask both repair the decision.} One loop follows too few links; eight loops, or one sub-question per link, reach the room.
\begin{small}\begin{verbatim}
Several things were put away in a house.

The map is inside the red jar. The silver box is in the bedroom. The red jar is inside the
  white jar. The letter is inside the silver bag. The silver bag is inside the red tin. The red
  tin is in the office. The pink chest is inside the silver box. The white jar is in the
  garage. The ticket is inside the pink chest.

In which room is the map?
Options: the attic, the garage, the bedroom, the office, the studio
Correct: the garage

LOOP (direct decision, one call)
  k=1: the office 0.90, the bedroom 0.05, the garage 0.04  -> the office, wrong
  k=8: the garage 0.83, the bedroom 0.14, the office 0.02  -> the garage, correct

ASK, k=8: follow the links from the target until a room is named
  "What container or room is the map directly in?"  -> red jar (0.99)
  "What container or room is the red jar directly in?"  -> white jar (0.97)
  "What container or room is the white jar directly in?"  -> garage (1.00)
  Composer: the walk ends in the garage -> correct
\end{verbatim}\end{small}

\paragraph{ALFWorld: ask (lookup) repairs a rule of the task.} The task requires a step (cooling, heating or cleaning, or the lamp) that the direct decision skips; the cloth must be cleaned at a sink before it is put down.
\begin{small}\begin{verbatim}
You are in the middle of a room. Looking quickly around you, you see a cabinet 4, a cabinet 3,
  a cabinet 2, a cabinet 1, a countertop 1, a garbagecan 1, a handtowelholder 2, a
  handtowelholder 1, a sinkbasin 2, a sinkbasin 1, a toilet 1, a toiletpaperhanger 1, and a
  towelholder 1.

Your task is to: put a clean cloth in countertop.
> go to countertop 1
You arrive at countertop 1. On the countertop 1, you see a candle 1, a cloth 3, and a
  spraybottle 1.
> take cloth 3 from countertop 1
You pick up the cloth 3 from the countertop 1.

Options: go to cabinet 1, go to cabinet 4, go to cabinet 3, go to towelholder 1, go to cabinet
  2, go to handtowelholder 2, go to sinkbasin 2, move cloth 3 to countertop 1, go to
  handtowelholder 1, go to toiletpaperhanger 1
Correct: go to sinkbasin 2

LOOP (direct decision, one call)
  k=1: move cloth 3 to countertop 1 0.33, go to towelholder 1 0.31, go to handtowelholder 2
  0.08  -> move cloth 3 to countertop 1, wrong
  k=8: move cloth 3 to countertop 1 0.50, go to towelholder 1 0.13, go to cabinet 1 0.09  ->
  move cloth 3 to countertop 1, wrong

ASK (lookup), k=8: the composer asks only what its plan needs, in order
  "Are you carrying a cloth?"  -> yes (1.00)
  "Does the text contain a line that begins "You clean the cloth"?"  -> no (0.98)
  "Which place did the last "go to" command in the text take you to?"  -> countertop 1 (1.00)
  Composer: -> go to sinkbasin 2, correct
\end{verbatim}\end{small}

\section{Wording of the chain sub-question}
\label{app:wording}

Ask depends on sub-questions that the model understands as intended. Our first version of the chain sub-question was ``What is the $x$ directly inside?'', with the facts of ask-in-state written as ``The $x$ is directly inside the $y$''. The state, however, describes the last link as ``The box is in the hallway'', and SanSi rarely accepted a room as the thing a container is \emph{inside}: on seed 0, the link to the room was answered correctly \NProbeChainRoomOldA\% of the time at $k=1$ and \NProbeChainRoomOldH\% at $k=8$, while the links between containers, phrased like the state, were answered correctly \NProbeChainContOldH\% of the time at $k=8$. Ask then reached only \NChainAskOldH\% at $k=8$. Changing the sub-question to ``What container or room is the $x$ directly in?'', and the facts to ``directly in'', raised the accuracy on the link to the room to \NProbeChainRoomH\% and that of ask on the same seed to \NChainAskSzeroH\%. Every result in the main text uses the second wording; the first is kept here because it shows that ask inherits the model's sensitivity to the phrasing of each call, and that a decomposition has to be checked sub-question by sub-question.

\section{Shared state prefix}
\label{app:prefix}

\begin{figure}[h]
  \centering
  \includegraphics[width=\textwidth]{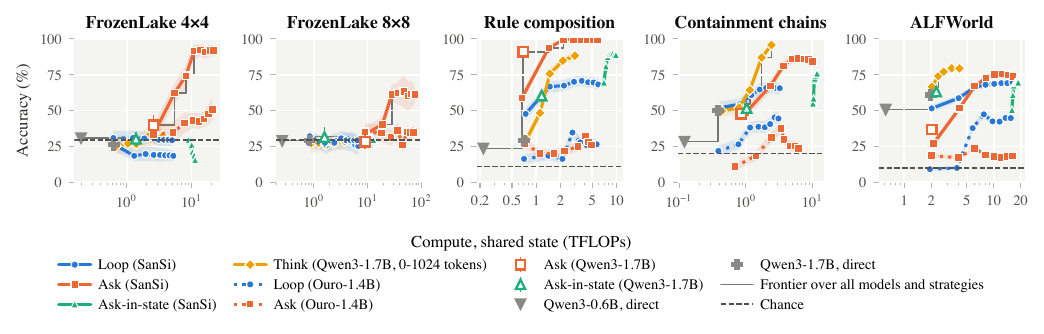}
  \caption{As \Cref{fig:pareto}, for all five task families including FrozenLake $8{\times}8$, with the cost of every condition that makes several calls on the same state counted with the state computed once. Symbols as in \Cref{fig:pareto}.}
  \label{fig:pareto-prefix}
\end{figure}

Every sub-question of ask, and the decision of ask-in-state, starts with the same state. A model that keeps the keys and values of the state in a cache computes them once, at the largest loop budget used, and each call then pays only for its own question and options. With $S$ the number of state tokens, $T_i$ the length of call $i$ and $k_i$ its loop budget, the cost of a decision becomes
\begin{equation}
  C_{\text{shared}} = 2P\Big(S\max_i k_i + \sum_i k_i\,(T_i - S)\Big).
\end{equation}
For a looped model the cache has to hold the keys and values of every loop. \Cref{fig:pareto-prefix} redraws \Cref{fig:pareto} with this cost. Ask on the rule task then costs \NCompAskOverLoopPrefix{} times the direct decision at the same budget, against \NCompAskOverLoop{} without sharing, and lies above loop at every budget; on the chains the ratio falls from \NChainAskOverLoop{} to \NChainAskOverLoopPrefix, and on FrozenLake from \NFLfourAskOverLoop{} to \NFLfourAskOverLoopPrefix{} ($4{\times}4$) and from \NFLeightAskOverLoop{} to \NFLeightAskOverLoopPrefix{} ($8{\times}8$). The ordering of the conditions on the synthetic tasks found in \Cref{sec:pareto} is unchanged, except that ask on the rule task wins at every budget rather than from two loops on. On ALFWorld sharing changes the comparison, as \Cref{sec:pareto} reports: only with the transcript computed once does ask (lookup) cost about as much as the direct decision at the same loop budget. \Cref{fig:phase}b redraws the map of the most accurate condition with this cost.

\section{Measured latency}
\label{app:latency}

\begin{figure}[h]
  \centering
  \includegraphics[width=\textwidth]{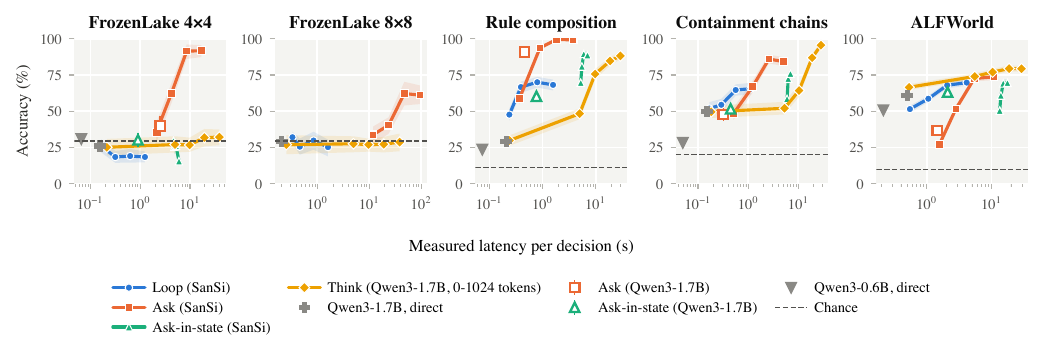}
  \caption{Accuracy against measured latency per decision (log scale), one decision at a time on the laptop GPU (\Cref{app:latency}). Accuracy is on all decisions of three seeds, as in \Cref{fig:pareto}; latency is the mean over twelve timed decisions per task family of seed 0. Lines trace SanSi's loop and ask at $k=1,2,4,8$ and Qwen3-1.7B's thinking budgets $G=0,\dots,1024$.{} SanSi's ask-in-state, Qwen3-1.7B's ask and ask-in-state (open markers) and Qwen3-0.6B's direct decision are drawn as in \Cref{fig:pareto}, on all task families except FrozenLake $8{\times}8$.{} Ask is ask (map) on FrozenLake and ask (lookup) on ALFWorld. Dashed: chance. Bands: 95\% bootstrap intervals of the accuracy (\Cref{sec:tasks}).}
  \label{fig:latency}
\end{figure}

\Cref{eq:cost} counts operations. An agent that waits for its next action pays in time, and neither calls that depend on earlier answers nor tokens generated one after another can run in parallel. We therefore timed every condition for one decision at a time on the laptop GPU (\Cref{app:impl}), on twelve decisions per task family of seed 0, spread over the variable that sets the difficulty: SanSi's direct decision and its ask at $k=1$, 2, 4 and 8; Qwen3-1.7B's direct decision; and Qwen3-1.7B thinking for up to 1024 tokens and stopping at the end of its thought, with the time of a budget $G$ taken at its $G$-th token plus the readout on its cache. Ask sends its sub-questions one after another, in the order its composer asks them, and encodes the state again in every call, as the cost of \cref{eq:cost} assumes; the cells of ask (map) do not depend on each other and are sent as one batch. For \Cref{fig:latency} we also timed, on the same decisions except those of FrozenLake $8{\times}8$, SanSi's ask-in-state (its sub-questions at $k=8$, independent ones in one batch, then the decision at each $k$), Qwen3-1.7B's ask and ask-in-state, replaying its own answers so that it asks the sub-questions it asked, and Qwen3-0.6B's direct decision. \Cref{fig:latency} plots the accuracy of every condition on all decisions against its mean time on the timed ones.

One decision at a time, Qwen3-1.7B generates about 26 tokens per second, so a thought of 1024 tokens takes about 40 seconds; on the chains, thinking takes \NLatChainThinkE{} s per decision on average, against \NLatChainLoopH{} s for SanSi's decision at eight loops and \NLatChainAskH{} s for its ask. Measured in time, reasoning in tokens falls far behind where FLOPs put it close. On the rule task ask at two loops reaches \NCompAskB\% in \NLatCompAskB{} s, while think needs \NLatCompThinkE{} s for \NCompThinkMax\%; on the chains, in the time of ask at eight loops (\NLatChainAskH{} s, \NChainAskH\%), think gets through 128 tokens and reaches \NChainThinkOneTwentyEight\%. ALFWorld is the exception: Qwen3-1.7B's decision after 128 thinking tokens (\XAlfThinkB\%, \NLatAlfThinkB{} s) is level with ask (lookup) at four loops (\XAlfAskLookupD\%, \NLatAlfAskD{} s), both ahead of SanSi's direct decision at four loops (\XAlfLoopD\%, \NLatAlfLoopD{} s). Ask costs about as much time, relative to the direct decision, as its FLOPs do, because its calls run one after another and the cells of a map, though batched, still fill the GPU: on $4{\times}4$ maps ask (map) at eight loops takes \NLatFLfourAskH{} s against \NLatFLfourLoopH{} s for the direct decision. Computing the state once for all calls (\Cref{app:prefix}) would shorten ask, as it lowers its FLOPs.

\section{FrozenLake: sub-questions and facts in the state}
\label{app:fl}

This section adds to \Cref{sec:planning} the decompositions that fail and the conditions that write hole counts into the state. With more loops SanSi's mean confidence in its direct decision rises from \NFLfourConfLoopA\% at $k=1$ to \NFLfourConfLoopH\% at $k=8$, while its accuracy falls.

The decision needs the values of the next states, which depend on the whole map, and whether asking helps depends on what is asked (\Cref{tab:probes}). The local decomposition asks, for every move, how many of the three cells it may land on are holes. SanSi answers this poorly (\NProbeHolesFourH\% correct at $k=8$ on $4{\times}4$ maps), because counting the holes among three cells is itself a composition of three lookups. Asking about each neighbouring cell instead (``the cell directly below you'') is also unreliable (\NProbeNeighFourH\%), because it requires locating the agent and then a neighbour in the text grid. Ask (local), built on the hole counts, therefore reaches at most \NFLfourLocalBest\% on $4{\times}4$ maps. A cell named by its row and column is read much better (\NProbeCellFourH\% at $k=8$ on $4{\times}4$ maps). The whole-map decomposition reads every cell this way and leaves the planning to value iteration. The model then does no planning at all: ask (map) measures how well it reads the map, and value iteration supplies the plan. It chooses an optimal move in \NFLfourAskBest\% of the decisions on $4{\times}4$ maps although not every cell is read correctly, because many reading errors do not change the best move. Over whole episodes, the policy it induces reaches the goal \NFLfourPolAsk\% of the time, against \NFLfourPolOpt\% for the optimal policy and \NFLfourPolLoop\% for the eight-loop decision (\Cref{app:policy}).

Writing hole counts into the state shows the same two limits. Facts-in-state, which appends to the state the true number of holes among the three cells each move may land on (\Cref{app:prompts}), lifts SanSi to \NFLfourFactsC\% at $k=3$, so the model can use local facts that it cannot compute itself. At one loop it reads the counts but takes the move with the most holes in \NFLfourFactsMostA\% of the decisions, which puts its accuracy, \NFLfourFactsA\%, far below chance; at three loops it takes the move with the fewest in \NFLfourFactsFewestC\%. With its own hole counts in the state instead (ask-in-state) it reaches only \NFLfourAskStateH\% at $k=8$. With more loops the accuracy with the true counts falls again, to \NFLfourFactsH\% at $k=8$: as in the direct decision, extra loops push the model towards ``down'', even with the hole counts in its state. It chooses ``down'' in \NFLfourFactsDownC\% of these decisions at $k=3$ and in \NFLfourFactsDownH\% at $k=8$. And even with true answers, the local decomposition is limited by its own rule (fewest holes first) to \NFLfourLocalGold\% on $4{\times}4$ maps; a decomposition must be both answerable by the model and sufficient for the decision.

\section{FrozenLake episodes}
\label{app:policy}

\begin{table}[h]
  \caption{Probability (\%) of reaching the goal from the start cell when every state is played with the move chosen by each condition, averaged over the maps of three seeds and computed exactly by solving the linear system of the induced Markov chain. States in which every move is optimal are played optimally.}
  \label{tab:policy}
  \centering
  \small
  \begin{tabular}{lcc}
\toprule
Policy & $4{\times}4$ & $8{\times}8$ \\
\midrule
SanSi, loop $k{=}1$ & 20.7 & 0.8 \\
SanSi, loop $k{=}8$ & 18.9 & 0.8 \\
Qwen3-1.7B, direct & 16.1 & 1.0 \\
Think: Qwen3-1.7B, 1024 tok. & 19.8 & 1.7 \\
SanSi, ask (local, $k{=}8$) & 27.6 & 0.8 \\
SanSi, ask (map, $k{=}8$) & 75.5 & 9.1 \\
\midrule
Optimal policy & 82.9 & 69.9 \\
\bottomrule
\end{tabular}
\end{table}

Per-state accuracy does not show how errors add up over an episode. \Cref{tab:policy} therefore gives, for each condition, the probability that the policy it induces reaches the goal. On $4{\times}4$ maps ask (map) reaches the goal \NFLfourPolAsk\% of the time against \NFLfourPolOpt\% for the optimal policy, while the looped decision reaches it \NFLfourPolLoop\% of the time. On $8{\times}8$ maps an episode visits many more states and a single wrong move next to a hole is often fatal, so even ask (map), which is right on most states, reaches the goal only \NFLeightPolAsk\% of the time (optimal: \NFLeightPolOpt\%).

\section{Decompositions written by a language model}
\label{app:auto}

All ask conditions in the main text use decompositions that we wrote for each task family. To see whether a language model can write them instead, we asked planners of increasing strength to write the program that ask runs: a Python function \texttt{decide(state, question, options, ask)} that returns the index of the chosen option and may call \texttt{ask(q, opts)} to have SanSi answer a sub-question \texttt{q} about the same state. The prompt is the same for every family and every planner. It describes what the reader answers reliably (single facts stated in the text) and what it does not (combining facts, planning), asks for a function that breaks the decision into such facts and combines the answers in Python, and shows three solved decisions from a separate development seed. The open planners, Qwen3-1.7B, Qwen3-4B and Qwen3-8B (4-bit weights), write in thinking mode; one that has not finished thinking after 6000 tokens is made to close its thoughts and write the function. Claude Opus 5.5 is called through Claude Code in print mode, with no tools, no project files and a neutral system prompt, so that it sees only the prompt. Each planner wrote four programs per family, run in a restricted Python environment (standard library only, at most 80 calls and $10^8$ executed lines per decision). To check that a program uses SanSi's answers rather than reading the decision off the state itself, we also run it with \texttt{ask} returning a uniformly random option.

The prompt, without its three examples, is the following.
\begin{small}\begin{verbatim}
You will write a Python function that makes a decision by asking a reader model simple
questions.

The reader model reads a text state and answers one multiple-choice question about it in a
single fast pass. It is reliable when the answer is a single fact stated in the text, for
example whether the text says something or what a named object or cell is. It is unreliable
when the answer needs several facts to be combined, counting, or reasoning several steps ahead.
Every call costs time, so do not ask more than you need.

Decisions like the ones below need several facts to be combined, and the reader often gets them
wrong when it is asked the decision question directly. Your function should therefore break the
decision into simpler questions, each about a single fact stated in the state, and combine
their answers in Python.

Write

def decide(state: str, question: str, options: list[str], ask) -> int

which returns the index of the chosen option. Inside it, call ask(q, opts), where q is a
question string and opts is a list of 2 to 26 option strings; the reader answers q about the
same state and ask returns the index of the option it chose. Do all the combining of the
answers (logic, arithmetic, search, planning) in Python. You may use the text of the state,
question and options to find names, numbers and phrases for your questions and options, but do
not take the decision from the text yourself: in deployment the states are written freely, so
every fact the decision depends on must come from ask(). Only the Python standard library is
available. The function must work for any decision of the kind shown below, not only for these
examples.

<three solved decisions of the task family, each given as: Example n, State, Question, Options
numbered from 0, Correct answer: option i>

Reply with the complete function (and any helpers it needs) in one ```python code block.
\end{verbatim}\end{small}

Its description of the reader names ``what a named object or cell is'' among the facts the reader answers reliably, and it asks for any planning to be done in Python. Both reflect what we found by hand (\Cref{app:fl}): a cell named by its row and column is read reliably, and the planning is left to code. The planners are thus told part of the answer, and \Cref{tab:auto} measures how well they decompose a decision from this description and three examples, not from the examples alone.

For the open planners we added a repair step. The program is run on six further development decisions per task, and the planner is shown up to three decisions it got wrong, with each call it made, SanSi's answers, and any error and its line; it then rewrites the function. We allow two rounds and keep the version that is right on most development decisions.

\Cref{tab:auto} compares all planners on the same twenty decisions per task of seed 0, with SanSi at $k=8$; picking the best of four programs on these decisions favours the generated programs. The open planners up to 4B parameters write no program that uses the answers on FrozenLake, and their best programs on the chains and the rules stay below the hand-written ones. Qwen3-8B finds the hand-written decomposition of the rule task (ask each condition in order, return the action of the first that holds), but not those of the other tasks. Every program of Claude Opus 5.5 runs and uses SanSi's answers, and each has the structure of ours: it asks the rule conditions in order, walks the chain one link at a time, or reads every cell of the map and runs value iteration.

The programs keep their accuracy on the full data, not only on the twenty decisions used to pick them. The four Claude programs for the rule task reach \XAutoClaudeCompMin--\XAutoClaudeCompMax\% on \XAutoClaudeCompN{} decisions from \XAutoClaudeCompSeeds{} seeds (hand-written ask: \XAutoClaudeCompHand\%; random answers: \XAutoClaudeCompRand\%), and the two Qwen3-8B programs that decompose each reach \XAutoQwenCompMin\% on all \XAutoQwenCompN{} rule decisions. The Claude chain programs reach \XAutoClaudeChainMin--\XAutoClaudeChainMax\% (hand-written ask: \XAutoClaudeChainHand\%), and on the FrozenLake maps of seed 0 its programs reach \XAutoClaudeFLfourMin--\XAutoClaudeFLfourMax\% on $4{\times}4$ and \XAutoClaudeFLeightMin--\XAutoClaudeFLeightMax\% on $8{\times}8$ maps (hand-written ask (map): \XAutoClaudeFLfourHand\% and \XAutoClaudeFLeightHand\%). A strong planner thus writes decompositions as good as ours from three examples; a small planner does so only for the simplest structure.

\begin{table}[h]
  \centering
  \caption{Programs written by planners for ask (\Cref{app:auto}), on the same twenty decisions per task of seed 0. For each task: the accuracy of SanSi's direct decision and of hand-written ask on these decisions (ask (map) on FrozenLake), both at $k=8$. For each planner: the number of its four programs that run without error on most decisions, and the accuracy at $k=8$ of the best of these, with SanSi's answers and with random answers to its sub-questions.}
  \label{tab:auto}
  \small
  \begin{tabular}{llccc}
\toprule
Task & Programs from & Run & Best (\%) & Random answers (\%) \\
\midrule
\multicolumn{5}{l}{\emph{Chains} (20 decisions; direct 65\%, hand-written ask 80\%)} \\
 & Qwen3-1.7B & 3/4 & 35 & 35 \\
 & Qwen3-4B & 2/4 & 70 & 30 \\
 & Qwen3-4B + repair & 3/4 & 70 & 30 \\
 & Qwen3-8B & 1/4 & 70 & 45 \\
 & Qwen3-8B + repair & 2/4 & 70 & 30 \\
 & Claude Opus 5.5 & 4/4 & 95 & 15 \\
\multicolumn{5}{l}{\emph{Rules} (20 decisions; direct 60\%, hand-written ask 100\%)} \\
 & Qwen3-1.7B & 2/4 & 10 & 10 \\
 & Qwen3-4B & 2/4 & 25 & 10 \\
 & Qwen3-4B + repair & 2/4 & 70 & 15 \\
 & Qwen3-8B & 2/4 & 100 & 20 \\
 & Qwen3-8B + repair & 4/4 & 100 & 20 \\
 & Claude Opus 5.5 & 4/4 & 100 & 30 \\
\multicolumn{5}{l}{\emph{FrozenLake 4$\times$4} (20 decisions; direct 10\%, hand-written ask 90\%)} \\
 & Qwen3-1.7B & 0/4 & -- & -- \\
 & Qwen3-4B & 1/4 & 40 & 40 \\
 & Qwen3-4B + repair & 2/4 & 50 & 50 \\
 & Qwen3-8B & 3/4 & 50 & 50 \\
 & Qwen3-8B + repair & 4/4 & 60 & 40 \\
 & Claude Opus 5.5 & 4/4 & 85 & 5 \\
\multicolumn{5}{l}{\emph{FrozenLake 8$\times$8} (20 decisions; direct 30\%, hand-written ask 60\%)} \\
 & Qwen3-1.7B & 0/4 & -- & -- \\
 & Qwen3-4B & 1/4 & 45 & 40 \\
 & Qwen3-4B + repair & 2/4 & 45 & 40 \\
 & Qwen3-8B & 3/4 & 30 & 30 \\
 & Qwen3-8B + repair & 4/4 & 30 & 30 \\
 & Claude Opus 5.5 & 4/4 & 70 & 15 \\
\bottomrule
\end{tabular}

\end{table}

\section{Controls for the knowledge of the composer}
\label{app:controls}

A composer knows how to combine the facts: it checks the rules in order of priority, walks a chain one link at a time, or, on FrozenLake, runs a whole planning algorithm. Loop and think do not receive this knowledge, so a gap between them and ask could come from the knowledge rather than from where the combining happens. Two controls separate the two (\Cref{tab:controls}).

The first gives loop and think the procedure that the composer runs. We append to the state a paragraph that describes it in words (\emph{algorithm in the state}). For the rules it says to check the conditions in order of priority, take the action of the first that is true, and otherwise the default; for the chains, to follow the target's links one at a time until a room. For FrozenLake it reads: ``How to solve it: the value of a cell is the probability of eventually reaching the goal from it when you play well; a hole is worth 0 and the goal is worth 1. A move from a cell lands you, with probability 1/3 each, on the cell in that direction and on the cells in the two perpendicular directions (you stay where you are if a move would leave the grid), so the move is worth the average of the values of these three cells. Work backwards from the goal: give every safe cell a value, update each value to that of the best move from the cell, and repeat until the values stop changing (value iteration). Then choose the move from your cell whose three landing cells have the highest average value.''

The second keeps the composer but replaces the calls of ask, one per fact, by a single one. Qwen3-1.7B, without thinking, is asked to write out every fact that the composer needs (\emph{extract}): the map as a grid of letters, ``yes'' or ``no'' for each of the four rule conditions, or every link of the story in the form \texttt{X -> Y}. Its output is parsed and handed to the composer of ask; an output that cannot be parsed counts as wrong. A call that generates $G$ tokens is charged $2P(T+G)$, as for think. SanSi cannot generate text, so for a comparison within one model we also let Qwen3-1.7B answer the sub-questions of ask one per call through the letter readout. A parser of our templated states followed by the composer gives the true answers and is therefore exact, as in the last row of \Cref{tab:controls}.

Describing the procedure helps only on the rule task. There it raises the eight-loop decision from \CtlCompLoop\% to \CtlCompLoopAlgo\% and think from \CtlCompThink\% to \CtlCompThinkAlgo\%, both still below ask; on the chains it changes neither. On FrozenLake neither plans with it: on $4{\times}4$ maps loop stays at \CtlFLfourLoopAlgo\% and think at \CtlFLfourThinkAlgo\%. None of Qwen3-1.7B's thoughts on FrozenLake ends within 1024 tokens (\CtlFLThinkAlgoFinished\%), so we also let it think for up to 4096 tokens on \CtlLongN{} decisions of seed 0. None of these thoughts ends either, and the decision is right in \CtlLongAcc\% of them.

Whether ask needs one call per fact depends on the fact. Facts that the state writes out can be copied in one generation. Qwen3-1.7B copies the map without an error in \CtlFLfourExtractMapExact\% of the decisions on $4{\times}4$ maps and \CtlFLeightExtractMapExact\% on $8{\times}8$ maps, and value iteration on its copy is right in \CtlFLfourExtract\% and \CtlFLeightExtract\% of them, at about one TFLOP per decision. On the chains extract reaches \CtlChainExtract\%, against \CtlChainAsk\% for SanSi's ask. A fact that needs a judgement, such as whether the observation ``the sink is empty and clean'' makes the condition ``the sink is full of dirty dishes'' true, is not read reliably in one generation. Qwen3-1.7B judges \CtlCompExtractCondAcc\% of the conditions correctly and all four in only \CtlCompExtractAllFour\% of the decisions, so extract reaches \CtlCompExtract\%, whereas the same model answering one condition per call reaches \CtlCompQwenAsk\%. Asking one fact per call is thus the way a decision model, which cannot generate, reads several facts, and it is also the more reliable way to read facts that need a judgement; for facts that the state writes out, a model that generates reads them all in one call.

\begin{table}[h]
  \centering
  \caption{Controls for the knowledge of the composer (\Cref{app:controls}), pooled over three seeds. Acc.: accuracy (\%) with its 95\% bootstrap interval (\Cref{sec:tasks}); TF: TFLOPs per decision (\cref{eq:cost}). Algorithm in the state: the composer's procedure, described in words after the state. Ask, best $k$: SanSi's ask at the loop budget with the highest accuracy, given in parentheses (ask (map) on FrozenLake). Ask, one pass: Qwen3-1.7B answering the same sub-questions through the letter readout. Extract + composer: Qwen3-1.7B writes out every fact in one generation without thinking, and the composer of ask combines them. Gold answers + composer: the composer applied to the true answers, which a parser of the templated states also gives.}
  \label{tab:controls}
  \footnotesize
  \setlength{\tabcolsep}{2.5pt}
  \begin{tabular}{lrrrrrrrr}
\toprule
 & \multicolumn{2}{c}{Rules} & \multicolumn{2}{c}{Chains} & \multicolumn{2}{c}{FL $4{\times}4$} & \multicolumn{2}{c}{FL $8{\times}8$} \\
 & Acc. [95\% CI] & TF & Acc. [95\% CI] & TF & Acc. [95\% CI] & TF & Acc. [95\% CI] & TF \\
\midrule
Loop, $k{=}8$ (SanSi) & 68.2 {\scriptsize[64, 72]} & 5.91 & 65.6 {\scriptsize[62, 69]} & 3.25 & 18.5 {\scriptsize[15, 22]} & 5.24 & 25.3 {\scriptsize[19, 31]} & 6.76 \\
\quad + algorithm in the state & 80.2 {\scriptsize[77, 83]} & 7.81 & 64.3 {\scriptsize[60, 68]} & 4.61 & 19.4 {\scriptsize[15, 25]} & 8.70 & 27.0 {\scriptsize[22, 33]} & 10.22 \\
Think, $G{=}1024$ (Qwen3-1.7B) & 88.2 {\scriptsize[86, 91]} & 3.03 & 95.6 {\scriptsize[94, 97]} & 2.44 & 32.2 {\scriptsize[27, 38]} & 3.58 & 28.7 {\scriptsize[22, 34]} & 3.77 \\
\quad + algorithm in the state & 96.0 {\scriptsize[94, 98]} & 2.98 & 95.9 {\scriptsize[94, 98]} & 2.80 & 30.3 {\scriptsize[26, 35]} & 4.01 & 33.2 {\scriptsize[27, 39]} & 4.20 \\
\midrule
Ask, best $k$ (SanSi) & 99.5\,(4) {\scriptsize[99, 100]} & 6.48 & 86.3\,(5) {\scriptsize[84, 89]} & 10.49 & 92.0\,(5) {\scriptsize[88, 96]} & 54.22 & 63.4\,(5) {\scriptsize[52, 74]} & 277.57 \\
Ask, one pass (Qwen3-1.7B) & 90.8 {\scriptsize[88, 93]} & 1.59 & 47.8 {\scriptsize[44, 52]} & 1.25 & 39.8 {\scriptsize[34, 47]} & 10.51 & 28.1 {\scriptsize[23, 33]} & 54.30 \\
\midrule
Extract + composer (Qwen3-1.7B) & 45.5 {\scriptsize[42, 50]} & 0.78 & 89.1 {\scriptsize[86, 91]} & 0.60 & 95.2 {\scriptsize[93, 97]} & 0.80 & 97.7 {\scriptsize[96, 99]} & 1.14 \\
Gold answers (or a parser) + composer & 100.0 & -- & 100.0 & -- & 100.0 & -- & 100.0 & -- \\
\bottomrule
\end{tabular}

\end{table}

\section{Loop and think in one model}
\label{app:samemodel}

\begin{figure}[h]
  \centering
  \includegraphics[width=\textwidth]{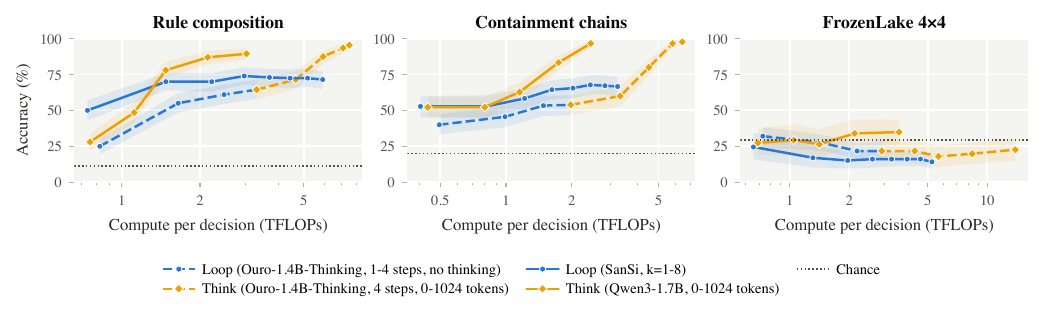}
  \caption{Loop and think in one model, on the decisions of seed 0. Dashed: Ouro-1.4B-Thinking, its decision without thinking at one to four recurrent steps (loop, blue) and at four steps with $G=0,\dots,1024$ thinking tokens (think, yellow). Solid: SanSi at loop budget $k=1,\dots,8$ and Qwen3-1.7B with $G=0,\dots,1024$ thinking tokens. Compute per decision by \cref{eq:cost}, log scale. Shaded bands are 95\% bootstrap intervals (\Cref{sec:tasks}); the dotted line is the accuracy of a uniformly random choice.}
  \label{fig:samemodel}
\end{figure}

The main comparison of loop and think uses two models, SanSi and Qwen3-1.7B, which differ in their training as well as in how they spend compute. Ouro-1.4B-Thinking lets us compare the two within one model. It is the Ouro-1.4B backbone, the one under SanSi, fine-tuned by its authors on reasoning traces at four recurrent steps per token \citep{zhu2025ouro}. We read it as Qwen3-1.7B (\Cref{app:impl}): the chat template with thinking enabled, greedy decoding, the thought ended after its first $G$ tokens, and the option letters read after ``Answer: (''. Loop is its decision at $G=0$ with the number of recurrent steps per token set to 1, 2, 3 or 4; think uses four steps and $G$ up to 1024. Every token then costs the parameters times the number of steps (\cref{eq:cost}). We ran the \NOTn{} decisions of seed 0, and \Cref{fig:samemodel} shows SanSi and Qwen3-1.7B on the same decisions.

The pattern across models holds within this one. Looping from one to four steps raises the decision from \NOTCompLoopUOne\% to \NOTCompLoopUFour\% on the rules and from \NOTChainLoopUOne\% to \NOTChainLoopUFour\% on the chains; thinking for 1024 tokens at four steps reaches \NOTCompThinkMax\% and \NOTChainThinkMax\%, at least as high as Qwen3-1.7B on these decisions (\NCompThinkSzeroMax\% and \NChainThinkSzeroMax\%). On FrozenLake neither helps: on $4{\times}4$ maps the decision falls from \NOTFLfourLoopUOne\% at one step to \NOTFLfourLoopUFour\% at four, and thinking reaches \NOTFLfourThinkMax\%. Since every token passes four times through its layers, Ouro-1.4B-Thinking pays more for the same accuracy: on the chains \NOTChainThinkFiveTwelveCost{} TFLOPs per decision for \NOTChainThinkFiveTwelve\% with 512 thinking tokens, against \NChainThinkSzeroMaxCost{} TFLOPs for Qwen3-1.7B's \NChainThinkSzeroMax\% with 1024.

\section{Accuracy by task difficulty}
\label{app:depth}

\Cref{fig:depth} shows how the accuracy of each remedy changes with the difficulty of the decision: the position of the first rule that holds on the rule task (\Cref{sec:loop}), and the number of links to the room on the chain task (\Cref{sec:loop,sec:decomp,sec:think}).

\section{Misread facts and the phase map}
\label{app:accounting}

A decomposition does not need every fact read correctly, only those its composer is sensitive to. Value iteration changes its move for a misread of about \AccFLFourSensH{} of the 16 cells of a $4{\times}4$ map, so ask (map) is right in \AccFLFourObsH\% of the decisions although all cells are read correctly only \AccFLFourNaiveH\% of the time. On the chains, \AccChainAhead\% of the misread links name an object further along the same chain and do no harm, and ask declines with the length of the chain because long chains are misread more often (\AccChainEpsF\% of the links at six, against \AccChainEpsC\% at three).

\begin{figure*}[t]
  \centering
  \includegraphics[width=\textwidth]{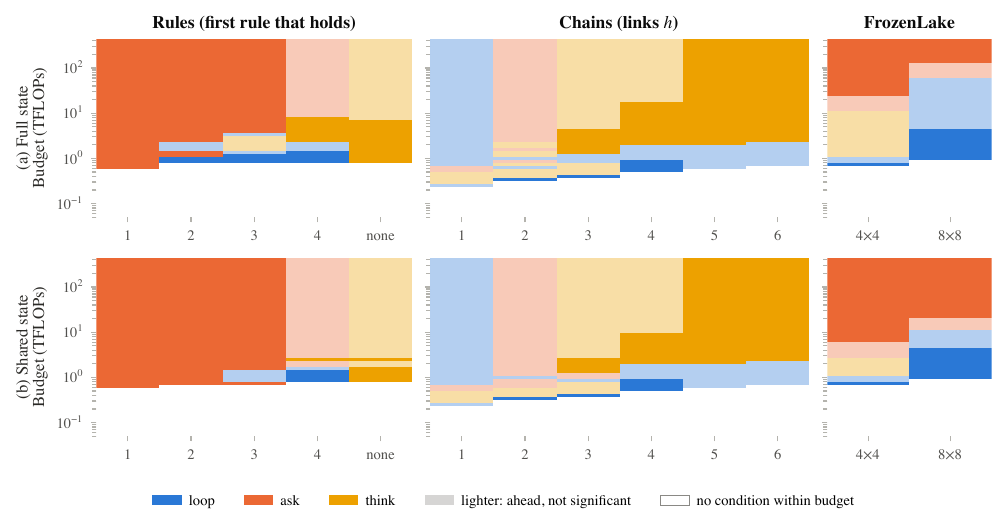}
  \caption{The most accurate condition at each compute budget per decision (vertical axis, log scale), for each value of the variable that sets the difficulty of a task family (horizontal axis): the position of the first rule that holds, the number of links of the chain, and the FrozenLake map size. Top row (a): every call is charged for the full state (\cref{eq:cost}); bottom row (b): the state is computed once and shared by all calls of a decision (\Cref{app:prefix}). A condition's accuracy at a budget is the highest it reaches at a cost no larger. Full colors: the lead over the runner-up is significant (paired bootstrap, \Cref{app:accounting}); light colors: it is not. White: no condition fits in the budget. Loop and ask are SanSi; think is Qwen3-1.7B.}
  \label{fig:phase}
\end{figure*}

This appendix gives how these counts are obtained, and how the map of \Cref{fig:phase} is drawn (\Cref{sec:pareto}). The counts use SanSi's cached answers to the sub-questions at eight loops, pooled over three seeds; they are counts, with no fitted quantity.

\textbf{FrozenLake.} SanSi's reading of a cell is summarized by a $3{\times}3$ confusion matrix between the true content (ice, hole, goal) and the content read, pooled over all maps of one size. A cell matters for a decision if misreading it changes the move: we replace the cell alone on the true map by each wrong content, weighted by how often SanSi reads that content for it, run the composer of ask (map) (the agent's own cell set to ice, value iteration, the move with the highest value), and record the probability $I_c$ that the move is then not optimal. Summed over the cells of a map, $\sum_c I_c$ is about \AccFLFourSensH{} of \AccFLFourCells{} cells on $4{\times}4$ maps and \AccFLEightSensH{} of \AccFLEightCells{} on $8{\times}8$ maps, averaged over decisions. The probability that every cell is read correctly is the product over cells of the rate at which SanSi reads a cell of that content correctly. SanSi's misreads matter less than this average suggests: the cells it actually misreads change the move in \AccFLFourHarmAct\% of cases on $4{\times}4$ maps, against \AccFLFourHarmInd\% for misreads spread over the map at the same rates.

\textbf{Chains.} For each link of the target's chain that SanSi reads wrongly, we follow the walk with this wrong answer and the true answer for every other object. Of the misread links, \AccChainAhead\% name an object further along the same chain, and the walk still reaches the right room; \AccChainBack\% name an object already visited, which ends the walk, and \AccChainOther\% lead onto another chain or to a wrong room. The rate of misread links grows with the length of the chain, from \AccChainEpsC\% at three links to \AccChainEpsF\% at six.

\textbf{Phase map.} For a structural cell (rule position, chain length or map size) and a budget $B$, each condition's accuracy is the highest it reaches over the budgets ($k$ or $G$) whose cost, averaged over the decisions of that cell, is at most $B$; the condition with the highest accuracy wins. The winner is marked significant if a paired bootstrap (1000 resamples of whole maps on FrozenLake and of decisions otherwise) puts its lead over the runner-up above zero at the 2.5\% level. Loop wins at the smallest budgets, and is ahead on chains of one link, where reading the state is enough. Ask wins the rule task once it can afford its sub-questions, except when no rule holds, where think does as well, and FrozenLake once it can afford to read the whole map. Think wins the chains from three links on, where most misread links send the walk of ask to a wrong room (\Cref{sec:decomp}). Computing the state once for all sub-questions moves the boundary of ask to several times smaller budgets (\Cref{fig:phase}b).

\section{Sub-question accuracy and routing}
\label{app:probes}

\begin{figure}[h]
  \centering
  \includegraphics[width=\textwidth]{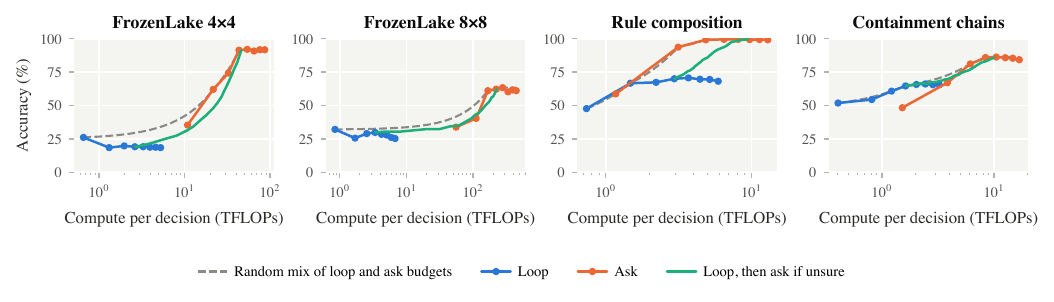}
  \caption{Loop, then ask if unsure. SanSi decides at $k=4$; if its confidence is below a threshold $\tau$, it also asks its sub-questions at $k=4$ and the composed answer is used. The green curve sweeps $\tau$ from 0 (never ask) to 1 (always ask). The dashed curve is the best accuracy reached by randomly choosing, per decision, between two of the loop and ask budgets, at the same average compute. Loop and ask are as in \Cref{fig:pareto}.}
  \label{fig:route}
\end{figure}

\Cref{tab:probes} gives SanSi's accuracy on every kind of sub-question of the synthetic tasks (\Cref{sec:errors,sec:planning}), and \Cref{fig:route} the accuracy and cost of looping first and asking only when unsure (\Cref{app:route}).

\begin{table}[h]
  \caption{Accuracy (\%) of SanSi's answers to each kind of sub-question, by loop budget $k$, pooled over seeds. $n$: number of sub-questions (FrozenLake cells are counted once per map). Relative: the cell next to the agent; absolute: the cell at a given row and column.}
  \label{tab:probes}
  \centering
  \small
  \setlength{\tabcolsep}{3pt}
  \begin{tabular}{lrcccc}
\toprule
Sub-question & $n$ & $k{=}1$ & $k{=}2$ & $k{=}4$ & $k{=}8$ \\
\midrule
FL 4: cell (absolute) & 672 & 57.3 & 70.8 & 89.1 & 90.8 \\
FL 4: holes in landing cells & 1256 & 8.4 & 54.2 & 53.4 & 38.2 \\
FL 4: neighbour (relative) & 1256 & 51.0 & 40.1 & 63.1 & 64.5 \\
FL 8: cell (absolute) & 576 & 43.9 & 59.4 & 73.1 & 68.9 \\
FL 8: holes in landing cells & 1408 & 8.5 & 44.7 & 48.4 & 47.4 \\
FL 8: neighbour (relative) & 1408 & 65.5 & 48.1 & 72.7 & 75.1 \\
Chains: link to a container & 1350 & 45.4 & 70.0 & 86.5 & 88.3 \\
Chains: link to a room & 540 & 86.3 & 92.6 & 96.7 & 96.3 \\
Rules: condition holds? & 2400 & 80.1 & 97.9 & 99.8 & 99.7 \\
\bottomrule
\end{tabular}
\end{table}

\subsection{Combining loop and ask}
\label{app:route}

A natural way to combine the remedies is to loop first and to ask only when the looped decision is unsure, using the probability of the chosen option as the confidence. \Cref{fig:route} shows this router with both budgets at four loops, sweeping the confidence threshold below which it asks, and compares it with the best random mixture of loop and ask budgets at the same average cost. Routing does not move the accuracy--compute frontier: on every task the router is within about one point of the random mixture. This holds even when the router's loop and ask budgets are chosen as the best of all 64 pairs on the evaluation data itself, the setting most favourable to routing; its largest gain over the random mixture is then \NFLfourRouteGain{} and \NFLeightRouteGain{} points on FrozenLake $4{\times}4$ and $8{\times}8$, \NCompRouteGain{} on the rule task and \NChainRouteGain{} on the chains.

Two reasons combine. First, the router pays for the loop decision on every item and for ask on top of it whenever it is unsure, while ask alone is already accurate at a low budget; on the rule task, for instance, asking at two loops costs about as much as the direct decision at four. Second, the confidence is only a moderate signal of the decision's correctness. Its area under the receiver operating characteristic curve (AUROC) for separating correct from wrong decisions at $k=8$ is \NCompAuroc{} on the rule task and \NChainAuroc{} on the chains, and on FrozenLake it is \NFLfourAuroc{} on $4{\times}4$ maps, below the 0.5 of a random score, because looping makes the model confident in the wrong move. Routing could only pay off where the looped decision is both cheap and mostly right, and its errors are flagged by low confidence; on our tasks one of these fails.

\section{Other looped decision models}
\label{app:models}

\begin{table}[h]
  \caption{The synthetic tasks with three looped decision models. $K$ is a model's largest loop budget (8 for SanSi, 4 for Lev); best $k$ gives the best accuracy of the direct decision over all budgets, with that budget in parentheses. Ask is ask (map) on FrozenLake. Facts: facts-in-state. Accuracy in \%, pooled over the seeds in parentheses.}
  \label{tab:models}
  \centering
  \small
  \begin{tabular}{llccccc}
\toprule
Task & Model (seeds) & Loop $k{=}1$ & Loop, best $k$ & Loop $k{=}K$ & Ask $k{=}K$ & Facts $k{=}K$ \\
\midrule
Rules & SanSi-1.4B (3) & 47.7 & 70.7\,(5) & 68.2 & 99.2 & 89.0 \\
 & SanSi-2.6B (3) & 61.3 & 82.5\,(4) & 81.2 & 100.0 & 92.8 \\
 & Lev-1.4B (3) & 47.7 & 67.2\,(3) & 63.3 & 99.8 & 78.3 \\
\midrule
Chains & SanSi-1.4B (3) & 51.9 & 66.1\,(6) & 65.6 & 84.3 & 79.1 \\
 & SanSi-2.6B (3) & 56.7 & 82.2\,(6) & 80.6 & 97.6 & 100.0 \\
 & Lev-1.4B (3) & 49.4 & 67.4\,(4) & 67.4 & 73.0 & 91.7 \\
\midrule
FL $4{\times}4$ & SanSi-1.4B (3) & 26.1 & 26.1\,(1) & 18.5 & 91.7 & 48.1 \\
 & SanSi-2.6B (3) & 24.8 & 24.8\,(1) & 17.5 & 96.8 & 81.2 \\
 & Lev-1.4B (3) & 24.5 & 24.5\,(1) & 22.0 & 79.3 & 75.2 \\
\midrule
FL $8{\times}8$ & SanSi-1.4B (3) & 32.1 & 32.1\,(1) & 25.3 & 61.1 & 71.0 \\
 & SanSi-2.6B (3) & 26.7 & 29.0\,(4) & 28.7 & 74.1 & 74.1 \\
 & Lev-1.4B (3) & 27.6 & 27.6\,(1) & 23.9 & 42.6 & 71.0 \\
\bottomrule
\end{tabular}

\end{table}

\Cref{tab:models} repeats the comparison of \Cref{sec:pareto,sec:planning} with SanSi-2.6B and Lev-1.4B, both over three seeds. The three findings of the main text hold for both models: ask repairs the rule task, the direct decision gains from loops on the chains but stays below ask, and on $4{\times}4$ FrozenLake maps more loops lower the accuracy of the direct decision while asking for the map raises it. Every state of the synthetic tasks fits Lev's input limit of 384 tokens, so Lev is evaluated on all decisions. Lev reads at most four loops, which limits ask on the chains and on $8{\times}8$ maps. Ouro-1.4B, the backbone of SanSi without decision training, reads the facts far less reliably (every link of the target's chain in \NChainReadAllOuro\% of the decisions, every rule condition in \NCompReadAllOuro\%), and its ask gains nothing over its direct decision (\NCompOuroAskH\% and \NChainOuroAskH\% at eight loops, against \NCompOuroLoopH\% and \NChainOuroLoopH\%; \Cref{app:full}).

\section{ALFWorld decisions}
\label{app:alfworld}

\textbf{Construction.} We use the text version of ALFWorld (TextWorld engine, unseen validation split, 134 games) and the four task types with one object: pick and place, look at an object under a lamp, and the clean, heat and cool variants of pick and place; tasks with two objects, movable receptacles or sliced objects are left out. The game's own expert reads hidden facts and walks to objects before it has seen them, so its actions cannot serve as labels; instead an explorer that sees only the transcript plays each game. It tracks, from the transcript alone, which objects it has seen in which receptacle, what it carries, which objects it has cleaned, heated or cooled and which receptacles are open. When these facts and the task determine the next command it takes that command, and the step becomes a decision; otherwise it searches, going to receptacles it has not visited in an order fixed by the seed and opening closed ones. In half of the episodes it leaves an object it has found for one to three further receptacles before returning to it, so that some decisions require the place where the object was seen. An object can lie on two stove burners at once; taking it from either counts as correct. Every decision is checked when it is built: the correct command must be admissible, and the composer applied to the true answers of the first decomposition must choose it. The ten options are the correct command and nine admissible wrong ones, half of them drawn from commands that mention the object, the destination, the appliance, the lamp or a receptacle where something was seen, and the rest at random. Transcripts are kept up to 4000 characters, about a thousand tokens.

\begin{table}[h]
  \caption{ALFWorld accuracy (\%) by kind of decision, pooled over three seeds, at $k=8$ for SanSi and with 1024 thinking tokens for think (Qwen3-1.7B). $n$: number of decisions.}
  \label{tab:alfstage}
  \centering
  \small
  \begin{tabular}{lrcccc}
\toprule
Decision & $n$ & Loop & Ask (state) & Ask (lookup) & Think \\
\midrule
Take a visible object & 546 & 97 & 79 & 83 & 94 \\
Go to the destination & 281 & 86 & 52 & 99 & 93 \\
Put the object down & 281 & 98 & 83 & 63 & 97 \\
Open the destination & 79 & 95 & 99 & 100 & 100 \\
Return to where it was seen & 416 & 45 & 19 & 18 & 45 \\
Return to a lamp seen & 24 & 21 & 0 & 42 & 67 \\
Go to the appliance first & 218 & 18 & 37 & 99 & 59 \\
Cool, heat or clean & 218 & 55 & 67 & 100 & 78 \\
Switch on the lamp & 54 & 13 & 100 & 100 & 94 \\
\bottomrule
\end{tabular}

\end{table}

\textbf{Decompositions.} Both decompositions feed the same composer: if the object is not carried, take it if it is in view, otherwise go to where it was seen; once it is carried, use the lamp (look tasks), go to the appliance and process the object if it has not been processed, otherwise go to the destination, open it if it is closed and put the object in. Ask (state) asks about the agent's situation (``Are you carrying a tomato?'', ``Are you at a fridge?'', ``Is there a tomato where you are now?''); ask (lookup) asks for the same facts at fixed places in the text (``Which place did the last `go to' command take you to?'', ``Does a line begin `You cool the tomato'?'', ``Does the last line say that you see a tomato?''). As for the chains, a sub-question is asked only when the composer reaches it, and ask-in-state lists the facts the composer asked. The lookup questions describe the same facts except in \the\numexpr\XAlfN-\XAlfLookupCeilN\relax{} decisions, where the last line of the transcript does not show the relevant fact; there its true answers lead to a wrong command. \Cref{tab:alfprobes} gives SanSi's accuracy on every sub-question it was asked. Lev-1.4B is not run on ALFWorld, since its input is limited to states of 384 tokens and the transcripts reach about a thousand.

\begin{table}[h]
  \caption{SanSi's accuracy (\%) on the ALFWorld sub-questions it was asked, by loop budget $k$, pooled over three seeds; $x$ is the task's object and $d$ its destination. $n$: number of sub-questions asked (on the gold path, and wherever the model's own answers led the composer).}
  \label{tab:alfprobes}
  \centering
  \small
  \begin{tabular}{llrccc}
\toprule
Decomposition & Sub-question & $n$ & $k{=}1$ & $k{=}4$ & $k{=}8$ \\
\midrule
both & Are you carrying a $x$? & 4234 & 54.7 & 95.3 & 90.0 \\
state & Where did you most recently see a $x$? & 572 & 56.3 & 92.7 & 93.2 \\
state & Is there a $x$ where you are now? & 989 & 55.7 & 57.3 & 67.4 \\
state & Are you at a fridge (microwave, sink)? & 902 & 42.0 & 65.9 & 71.6 \\
state & Are you at a $d$? & 1566 & 36.8 & 61.5 & 67.9 \\
state & Has the $x$ been cooled (heated, cleaned)? & 1535 & 58.0 & 80.3 & 72.2 \\
state & Are you at a $d$ that is closed? & 1481 & 59.3 & 76.4 & 80.7 \\
lookup & Does the last line say that you see a $x$? & 914 & 57.1 & 60.3 & 68.5 \\
lookup & Where did the last ``go to'' take you? & 1900 & 48.7 & 92.1 & 95.0 \\
lookup & Does a line begin ``You cool the $x$''? & 1535 & 62.0 & 99.9 & 98.4 \\
lookup & Does the last line say that something is closed? & 543 & 37.4 & 68.0 & 71.6 \\
\bottomrule
\end{tabular}

\end{table}

\textbf{Results.} Asking about the agent's situation does worse than not asking: ask (state) reaches \XAlfAskStateH\%. As with the hole counts on FrozenLake (\Cref{app:fl}), these sub-questions are not lookups for the model. Whether the agent is at a fridge, or whether a tomato is where it stands, depends on the latest of many arrivals in a transcript of up to a thousand tokens, and SanSi answers these questions correctly only \XAlfProbeAtapp\% and \XAlfProbeHere\% of the time (\Cref{tab:alfprobes}). Splitting the errors of the one-loop decision as in \Cref{sec:errors}, with the sub-questions of ask (state), shows both sides. Composition errors are rare here (\XAlfErrComposeShare\% of the decisions); ask (state) repairs \XAlfErrComposeAsk\% of them and eight loops \XAlfErrComposeLoop\%. Of the reading errors that loops repair (\XAlfErrReadFixShare\%), ask (state) repairs \XAlfErrReadFixAsk\% and the direct decision at eight loops \XAlfErrReadFixLoop\%. The most frequent errors are those whose facts SanSi still misreads at eight loops (\XAlfErrReadStayShare\% of the decisions). Ask (state) repairs \XAlfErrReadStayAsk\% of them, because its own sub-questions fail on the same facts, while the direct decision at eight loops gets \XAlfErrReadStayLoop\% right.

Asking for the same facts at fixed places in the text works better. The place the last ``go to'' command led to and whether a line begins ``You cool the tomato'' are read correctly \XAlfProbeLoc\% and \XAlfProbeDonelit\% of the time, and ask (lookup) reaches \XAlfAskLookupD\% at four loops (\Cref{sec:pareto}). By kind of decision (\Cref{tab:alfstage} in \Cref{app:alfworld}), the decomposition is nearly exact where the action follows from a rule of the task, such as going to the fridge before the destination (\XAlfStageGotoappLookup\%, against \XAlfStageGotoappLoop\% for the direct decision) or switching on the lamp (\XAlfStageUselampLookup\% against \XAlfStageUselampLoop\%). The direct decision is better where the answer is in view, such as taking an object (\XAlfStageTakeLoop\% against \XAlfStageTakeLookup\%), and where the agent must return to an object it saw earlier (\XAlfStageGotoseenLoop\% against \XAlfStageGotoseenLookup\%). On these decisions the lookup that fails is ``Does the last line say that you see a tomato?'': SanSi answers it as if it asked whether a tomato appears anywhere in the text. A lookup that the model can answer is thus one about whether something is stated, not about where in the text it is stated.

\begin{table}[h]
  \caption{ALFWorld decisions (\XAlfN, pooled over three seeds; ten options, so chance is 10\%). Cost at $k=4$ in TFLOPs per decision, with every call charged in full and with the state computed once and shared by all calls of a decision (\Cref{app:prefix}). Ask (state) and ask (lookup) are the two decompositions of \Cref{sec:tasks}. Think is Qwen3-1.7B, costed at its thinking budget.}
  \label{tab:alfworld}
  \centering
  \small
  \setlength{\tabcolsep}{3pt}
  \begin{tabular}{lccccc}
\toprule
 & \multicolumn{3}{c}{Accuracy (\%)} & \multicolumn{2}{c}{TFLOPs, $k{=}4$} \\
\cmidrule(lr){2-4}\cmidrule(lr){5-6}
SanSi & $k{=}1$ & $k{=}4$ & $k{=}8$ & all & shared \\
\midrule
Loop & 51.5 & 67.9 & 69.7 & 8.1 & 8.1 \\
Ask (state) & 16.5 & 56.5 & 59.0 & 20.5 & 7.7 \\
Ask (lookup) & 27.1 & 72.6 & 73.7 & 20.0 & 8.2 \\
Ask-in-state & 50.5 & 69.2 & 69.6 & 50.5 & 17.1 \\
Facts-in-state & 49.3 & 71.3 & 72.2 & 9.1 & 9.1 \\
\midrule
Qwen3-1.7B & 60.7 & & & 2.0 & \\
Think, 256 tok. & 77.0 & & & 2.8 & \\
Think, 512 tok. & 79.4 & & & 3.4 & \\
Think, 1024 tok. & 79.3 & & & 4.1 & \\
\bottomrule
\end{tabular}

\end{table}

\section{Paired tests}
\label{app:paired}

The comparisons in the text are between conditions run on the same decisions, so we test them in pairs. Decisions on one FrozenLake map, or from one ALFWorld game, are not independent, so the test works on clusters: the map (per seed), the game (pooled over the three explorers), and on the rule and chain tasks the decision itself. For each cluster we sum the differences between the two conditions over its decisions; under the null hypothesis each sum is as likely to have either sign. Where every cluster holds one decision this is the two-sided exact McNemar test, a binomial test with probability $1/2$ on the decisions that only one condition answers correctly. With larger clusters we draw $2\times10^5$ random sign flips, so the smallest $p$ we can report is $10^{-5}$. \Cref{tab:paired} gives, for each comparison, the number of decisions and of clusters, the decisions that only one condition answers correctly, and $p$. Treating the decisions of a game as independent would overstate the evidence on ALFWorld: ask (lookup) at four loops against the direct decision at eight gives $p=\XAlfLookupVsLoopHpIid$ per decision but $p=\XAlfLookupVsLoopHp$ per game.

\begin{table*}[h]
  \caption{Paired tests of the comparisons in the text, pooled over three seeds. $n$: decisions; clusters: maps (FrozenLake), games (ALFWorld) or decisions (rules, chains). A only, B only: decisions that only A, or only B, answers correctly. $p$: two-sided sign-flip test over clusters, which is the exact McNemar test where every cluster is one decision.}
  \label{tab:paired}
  \centering
  \small
  \setlength{\tabcolsep}{4pt}
  \begin{tabular}{lllccccrrr}
\toprule
Task & Model & A against B & A (\%) & B (\%) & $n$ & Clusters & A only & B only & $p$ \\
\midrule
Rules & SanSi-1.4B & ask $k{=}2$ vs.\ loop $k{=}4$ & 93.7 & 70.0 & 600 & 600 & 165 & 23 & $1{\times}10^{-27}$ \\
Chains & SanSi-1.4B & ask $k{=}4$ vs.\ loop $k{=}6$ & 85.9 & 66.1 & 540 & 540 & 133 & 26 & $2{\times}10^{-18}$ \\
FL $4{\times}4$ & SanSi-1.4B & ask $k{=}8$ vs.\ loop $k{=}1$ & 91.7 & 26.1 & 314 & 42 & 211 & 5 & $<10^{-5}$ \\
ALFWorld & SanSi-1.4B & ask (lookup) $k{=}4$ vs.\ loop $k{=}4$ & 72.6 & 67.9 & 2117 & 117 & 412 & 314 & 0.004 \\
ALFWorld & SanSi-1.4B & ask (lookup) $k{=}4$ vs.\ loop $k{=}8$ & 72.6 & 69.7 & 2117 & 117 & 403 & 343 & 0.063 \\
Rules & SanSi-1.4B & ask $k{=}8$ vs.\ facts-in-state $k{=}8$ & 99.2 & 89.0 & 600 & 600 & 66 & 5 & $1{\times}10^{-14}$ \\
Rules & SanSi-2.6B & ask $k{=}8$ vs.\ facts-in-state $k{=}8$ & 100.0 & 92.8 & 600 & 600 & 43 & 0 & $2{\times}10^{-13}$ \\
Rules & Lev-1.4B & ask $k{=}4$ vs.\ facts-in-state $k{=}4$ & 99.8 & 78.3 & 600 & 600 & 129 & 0 & $3{\times}10^{-39}$ \\
Rules & SanSi-1.4B & ask-in-state $k{=}8$ vs.\ facts-in-state $k{=}8$ & 88.7 & 89.0 & 600 & 600 & 0 & 2 & 0.500 \\
Chains & SanSi-1.4B & ask $k{=}8$ vs.\ facts-in-state $k{=}8$ & 84.3 & 79.1 & 540 & 540 & 77 & 49 & 0.016 \\
Chains & SanSi-2.6B & ask $k{=}8$ vs.\ facts-in-state $k{=}8$ & 97.6 & 100.0 & 540 & 540 & 0 & 13 & $2{\times}10^{-4}$ \\
Chains & Lev-1.4B & ask $k{=}4$ vs.\ facts-in-state $k{=}4$ & 73.0 & 91.7 & 540 & 540 & 18 & 119 & $2{\times}10^{-19}$ \\
Chains & SanSi-1.4B & ask-in-state $k{=}8$ vs.\ facts-in-state $k{=}8$ & 75.9 & 79.1 & 540 & 540 & 4 & 21 & $9{\times}10^{-4}$ \\
ALFWorld & SanSi-1.4B & gold answers + code vs.\ facts-in-state $k{=}8$ & 100.0 & 72.2 & 2117 & 117 & 589 & 0 & $<10^{-5}$ \\
\bottomrule
\end{tabular}

\end{table*}

\section{Full results}
\label{app:full}

Every condition at every budget, pooled over three seeds, with 95\% bootstrap intervals (\Cref{sec:tasks}) and compute in TFLOPs per decision; the rows of Ouro-1.4B-Thinking, with the number of recurrent steps per token, are on seed 0 only (\Cref{app:samemodel}).

{\small
\begin{longtable}{lllcr}
\toprule
Model & Condition & Budget & Accuracy (\%) [95\% CI] & TFLOPs \\
\midrule
\multicolumn{5}{l}{\emph{FrozenLake 4$\times$4}} \\
SanSi & direct & $k{=}1$ & 26.1 [21.6, 31.0] & 0.66 \\
SanSi & direct & $k{=}2$ & 18.5 [14.3, 22.5] & 1.31 \\
SanSi & direct & $k{=}3$ & 19.7 [15.2, 24.2] & 1.97 \\
SanSi & direct & $k{=}4$ & 19.1 [14.3, 24.0] & 2.62 \\
SanSi & direct & $k{=}6$ & 18.8 [14.8, 23.2] & 3.93 \\
SanSi & direct & $k{=}8$ & 18.5 [14.7, 22.3] & 5.24 \\
SanSi & facts-in-state & $k{=}1$ & 7.6 [5.0, 10.3] & 0.88 \\
SanSi & facts-in-state & $k{=}8$ & 48.1 [43.4, 53.4] & 7.03 \\
SanSi & ask-in-state & $k{=}1$ & 29.6 [25.6, 33.3] & 22.56 \\
SanSi & ask-in-state & $k{=}8$ & 15.6 [11.5, 20.0] & 28.68 \\
SanSi & ask (local) & $k{=}1$ & 31.2 [26.3, 35.9] & 2.71 \\
SanSi & ask (local) & $k{=}2$ & 30.9 [26.2, 36.2] & 5.42 \\
SanSi & ask (local) & $k{=}3$ & 32.8 [26.8, 38.9] & 8.13 \\
SanSi & ask (local) & $k{=}4$ & 43.3 [37.3, 50.5] & 10.84 \\
SanSi & ask (local) & $k{=}6$ & 37.3 [31.6, 43.7] & 16.27 \\
SanSi & ask (local) & $k{=}8$ & 33.4 [27.8, 39.4] & 21.69 \\
SanSi & ask (neighbour) & $k{=}1$ & 34.4 [29.4, 39.3] & 2.82 \\
SanSi & ask (neighbour) & $k{=}2$ & 30.9 [26.1, 35.8] & 5.63 \\
SanSi & ask (neighbour) & $k{=}3$ & 31.8 [26.3, 37.6] & 8.45 \\
SanSi & ask (neighbour) & $k{=}4$ & 34.4 [29.3, 40.1] & 11.27 \\
SanSi & ask (neighbour) & $k{=}6$ & 36.0 [30.2, 41.7] & 16.90 \\
SanSi & ask (neighbour) & $k{=}8$ & 34.4 [28.8, 40.3] & 22.54 \\
SanSi & ask (map) & $k{=}1$ & 35.4 [28.1, 42.5] & 10.84 \\
SanSi & ask (map) & $k{=}2$ & 62.1 [55.2, 68.8] & 21.69 \\
SanSi & ask (map) & $k{=}3$ & 74.2 [65.8, 82.2] & 32.53 \\
SanSi & ask (map) & $k{=}4$ & 91.4 [85.4, 96.1] & 43.38 \\
SanSi & ask (map) & $k{=}6$ & 90.8 [85.8, 94.9] & 65.06 \\
SanSi & ask (map) & $k{=}8$ & 91.7 [87.4, 95.2] & 86.75 \\
SanSi & gold + ask (local) & $k{=}1$ & 85.7 [82.0, 89.4] & 0.00 \\
SanSi & gold + ask (map) & $k{=}1$ & 100.0 [100.0, 100.0] & 0.00 \\
Ouro-1.4B & direct & $k{=}1$ & 30.9 [25.3, 36.3] & 0.63 \\
Ouro-1.4B & direct & $k{=}2$ & 30.9 [26.1, 36.4] & 1.25 \\
Ouro-1.4B & direct & $k{=}4$ & 31.5 [27.4, 35.3] & 2.51 \\
Ouro-1.4B & direct & $k{=}8$ & 29.3 [25.0, 33.2] & 5.02 \\
Ouro-1.4B & facts-in-state & $k{=}1$ & 28.0 [23.0, 33.2] & 0.84 \\
Ouro-1.4B & facts-in-state & $k{=}8$ & 29.6 [25.4, 34.3] & 6.73 \\
Ouro-1.4B & ask-in-state & $k{=}1$ & 29.9 [25.3, 34.8] & 21.58 \\
Ouro-1.4B & ask-in-state & $k{=}8$ & 28.3 [23.8, 32.5] & 27.44 \\
Ouro-1.4B & ask (local) & $k{=}1$ & 31.2 [26.6, 36.2] & 2.59 \\
Ouro-1.4B & ask (local) & $k{=}2$ & 31.2 [26.6, 36.0] & 5.19 \\
Ouro-1.4B & ask (local) & $k{=}4$ & 31.2 [26.6, 36.0] & 10.37 \\
Ouro-1.4B & ask (local) & $k{=}8$ & 36.0 [31.4, 40.6] & 20.75 \\
Ouro-1.4B & ask (neighbour) & $k{=}1$ & 30.3 [26.1, 35.0] & 2.69 \\
Ouro-1.4B & ask (neighbour) & $k{=}2$ & 30.9 [25.6, 36.1] & 5.39 \\
Ouro-1.4B & ask (neighbour) & $k{=}4$ & 31.8 [26.4, 37.3] & 10.78 \\
Ouro-1.4B & ask (neighbour) & $k{=}8$ & 32.2 [27.3, 36.7] & 21.56 \\
Ouro-1.4B & ask (map) & $k{=}1$ & 33.4 [26.9, 40.3] & 10.37 \\
Ouro-1.4B & ask (map) & $k{=}2$ & 34.7 [27.5, 42.9] & 20.75 \\
Ouro-1.4B & ask (map) & $k{=}4$ & 43.0 [37.7, 48.4] & 41.49 \\
Ouro-1.4B & ask (map) & $k{=}8$ & 50.6 [43.3, 58.0] & 82.98 \\
Ouro-1.4B & gold + ask (local) & $k{=}1$ & 85.7 [82.2, 89.2] & 0.00 \\
Ouro-1.4B & gold + ask (map) & $k{=}1$ & 100.0 [100.0, 100.0] & 0.00 \\
Qwen3-0.6B & direct & $k{=}1$ & 30.9 [25.6, 35.5] & 0.20 \\
Qwen3-0.6B & facts-in-state & $k{=}1$ & 29.0 [24.6, 34.0] & 0.27 \\
Qwen3-0.6B & ask-in-state & $k{=}1$ & 26.4 [21.7, 31.5] & 1.09 \\
Qwen3-0.6B & ask (local) & $k{=}1$ & 31.2 [26.4, 36.2] & 0.82 \\
Qwen3-0.6B & ask (neighbour) & $k{=}1$ & 32.8 [28.1, 37.7] & 0.85 \\
Qwen3-0.6B & ask (map) & $k{=}1$ & 39.5 [32.3, 48.3] & 3.28 \\
Qwen3-0.6B & gold + ask (local) & $k{=}1$ & 85.7 [82.0, 89.5] & 0.00 \\
Qwen3-0.6B & gold + ask (map) & $k{=}1$ & 100.0 [100.0, 100.0] & 0.00 \\
Qwen3-1.7B & direct & $k{=}1$ & 26.1 [22.5, 30.0] & 0.64 \\
Qwen3-1.7B & facts-in-state & $k{=}1$ & 42.4 [36.9, 47.9] & 0.86 \\
Qwen3-1.7B & ask-in-state & $k{=}1$ & 30.3 [25.5, 35.2] & 3.50 \\
Qwen3-1.7B & ask (local) & $k{=}1$ & 31.2 [26.9, 36.1] & 2.64 \\
Qwen3-1.7B & ask (neighbour) & $k{=}1$ & 30.6 [26.1, 35.1] & 2.73 \\
Qwen3-1.7B & ask (map) & $k{=}1$ & 39.8 [32.9, 46.5] & 10.51 \\
Qwen3-1.7B & gold + ask (local) & $k{=}1$ & 85.7 [82.2, 89.3] & 0.00 \\
Qwen3-1.7B & gold + ask (map) & $k{=}1$ & 100.0 [100.0, 100.0] & 0.00 \\
Qwen3-1.7B & think & 0 tok. & 25.2 [19.9, 30.6] & 0.69 \\
Qwen3-1.7B & think & 128 tok. & 27.1 [22.2, 32.4] & 1.05 \\
Qwen3-1.7B & think & 256 tok. & 26.8 [21.9, 32.1] & 1.41 \\
Qwen3-1.7B & think & 512 tok. & 31.8 [25.9, 37.6] & 2.13 \\
Qwen3-1.7B & think & 1024 tok. & 32.2 [26.8, 37.5] & 3.58 \\
SanSi, first wording & direct & $k{=}1$ & 24.5 [16.0, 33.9] & 0.66 \\
SanSi, first wording & direct & $k{=}2$ & 17.0 [10.2, 24.5] & 1.31 \\
SanSi, first wording & direct & $k{=}3$ & 15.1 [9.2, 21.4] & 1.97 \\
SanSi, first wording & direct & $k{=}4$ & 16.0 [9.4, 22.7] & 2.62 \\
SanSi, first wording & direct & $k{=}5$ & 16.0 [11.0, 21.9] & 3.28 \\
SanSi, first wording & direct & $k{=}6$ & 16.0 [10.5, 21.2] & 3.93 \\
SanSi, first wording & direct & $k{=}7$ & 16.0 [11.0, 22.2] & 4.59 \\
SanSi, first wording & direct & $k{=}8$ & 14.2 [9.7, 19.2] & 5.24 \\
SanSi, first wording & facts-in-state & $k{=}1$ & 5.7 [2.2, 8.4] & 0.88 \\
SanSi, first wording & facts-in-state & $k{=}8$ & 42.5 [34.1, 51.4] & 7.03 \\
SanSi, first wording & ask-in-state & $k{=}1$ & 30.2 [21.2, 37.1] & 22.56 \\
SanSi, first wording & ask-in-state & $k{=}8$ & 12.3 [6.3, 19.6] & 28.68 \\
SanSi, first wording & ask (local) & $k{=}1$ & 25.5 [18.3, 33.0] & 2.71 \\
SanSi, first wording & ask (local) & $k{=}2$ & 25.5 [18.2, 33.0] & 5.42 \\
SanSi, first wording & ask (local) & $k{=}3$ & 30.2 [22.8, 38.1] & 8.13 \\
SanSi, first wording & ask (local) & $k{=}4$ & 38.7 [30.0, 48.4] & 10.84 \\
SanSi, first wording & ask (local) & $k{=}5$ & 41.5 [32.7, 50.5] & 13.55 \\
SanSi, first wording & ask (local) & $k{=}6$ & 33.0 [23.2, 45.2] & 16.27 \\
SanSi, first wording & ask (local) & $k{=}7$ & 32.1 [21.6, 45.3] & 18.98 \\
SanSi, first wording & ask (local) & $k{=}8$ & 29.2 [20.4, 39.2] & 21.69 \\
SanSi, first wording & ask (neighbour) & $k{=}1$ & 25.5 [18.4, 33.6] & 2.82 \\
SanSi, first wording & ask (neighbour) & $k{=}2$ & 23.6 [16.0, 32.6] & 5.63 \\
SanSi, first wording & ask (neighbour) & $k{=}3$ & 26.4 [16.8, 37.5] & 8.45 \\
SanSi, first wording & ask (neighbour) & $k{=}4$ & 32.1 [23.3, 42.6] & 11.27 \\
SanSi, first wording & ask (neighbour) & $k{=}5$ & 33.0 [23.8, 43.0] & 14.08 \\
SanSi, first wording & ask (neighbour) & $k{=}6$ & 31.1 [23.5, 40.6] & 16.90 \\
SanSi, first wording & ask (neighbour) & $k{=}7$ & 31.1 [21.9, 41.0] & 19.72 \\
SanSi, first wording & ask (neighbour) & $k{=}8$ & 30.2 [20.4, 41.4] & 22.54 \\
SanSi, first wording & ask (map) & $k{=}1$ & 28.3 [19.8, 37.4] & 10.84 \\
SanSi, first wording & ask (map) & $k{=}2$ & 56.6 [46.6, 66.1] & 21.69 \\
SanSi, first wording & ask (map) & $k{=}3$ & 71.7 [59.6, 83.7] & 32.53 \\
SanSi, first wording & ask (map) & $k{=}4$ & 90.6 [82.1, 98.1] & 43.38 \\
SanSi, first wording & ask (map) & $k{=}5$ & 92.5 [85.7, 98.2] & 54.22 \\
SanSi, first wording & ask (map) & $k{=}6$ & 88.7 [79.4, 96.2] & 65.06 \\
SanSi, first wording & ask (map) & $k{=}7$ & 89.6 [81.5, 96.6] & 75.91 \\
SanSi, first wording & ask (map) & $k{=}8$ & 87.7 [78.4, 95.2] & 86.75 \\
SanSi, first wording & gold + ask (local) & $k{=}1$ & 84.9 [79.8, 90.0] & 0.00 \\
SanSi, first wording & gold + ask (map) & $k{=}1$ & 100.0 [100.0, 100.0] & 0.00 \\
Ouro-1.4B-Thinking & think & 4 steps, 0 tok. & 21.7 [13.9, 28.9] & 2.92 \\
Ouro-1.4B-Thinking & think & 4 steps, 128 tok. & 21.7 [14.4, 29.1] & 4.29 \\
Ouro-1.4B-Thinking & think & 4 steps, 256 tok. & 17.9 [10.3, 25.6] & 5.66 \\
Ouro-1.4B-Thinking & think & 4 steps, 512 tok. & 19.8 [12.2, 27.4] & 8.39 \\
Ouro-1.4B-Thinking & think & 4 steps, 1024 tok. & 22.6 [15.2, 30.0] & 13.85 \\
Ouro-1.4B-Thinking & think & 1 steps, 0 tok. & 32.1 [24.5, 38.8] & 0.73 \\
Ouro-1.4B-Thinking & think & 2 steps, 0 tok. & 27.4 [21.5, 32.8] & 1.46 \\
Ouro-1.4B-Thinking & think & 3 steps, 0 tok. & 21.7 [16.3, 27.4] & 2.19 \\
\midrule
\multicolumn{5}{l}{\emph{FrozenLake 8$\times$8}} \\
SanSi & direct & $k{=}1$ & 32.1 [27.6, 36.0] & 0.85 \\
SanSi & direct & $k{=}2$ & 25.6 [20.0, 30.5] & 1.69 \\
SanSi & direct & $k{=}3$ & 29.0 [23.0, 34.6] & 2.54 \\
SanSi & direct & $k{=}4$ & 29.8 [22.8, 36.5] & 3.38 \\
SanSi & direct & $k{=}6$ & 27.8 [21.3, 35.3] & 5.07 \\
SanSi & direct & $k{=}8$ & 25.3 [19.5, 30.3] & 6.76 \\
SanSi & facts-in-state & $k{=}1$ & 11.6 [7.3, 15.4] & 1.07 \\
SanSi & facts-in-state & $k{=}8$ & 71.0 [63.9, 78.4] & 8.54 \\
SanSi & ask-in-state & $k{=}1$ & 28.7 [22.6, 33.8] & 28.82 \\
SanSi & ask-in-state & $k{=}8$ & 29.5 [24.3, 35.7] & 36.26 \\
SanSi & ask (local) & $k{=}1$ & 33.0 [27.2, 38.4] & 3.47 \\
SanSi & ask (local) & $k{=}2$ & 33.2 [27.7, 38.4] & 6.94 \\
SanSi & ask (local) & $k{=}3$ & 32.7 [25.3, 38.9] & 10.41 \\
SanSi & ask (local) & $k{=}4$ & 32.7 [26.4, 37.8] & 13.88 \\
SanSi & ask (local) & $k{=}6$ & 30.7 [25.2, 36.1] & 20.82 \\
SanSi & ask (local) & $k{=}8$ & 32.7 [27.0, 38.1] & 27.76 \\
SanSi & ask (neighbour) & $k{=}1$ & 31.8 [26.4, 37.8] & 3.58 \\
SanSi & ask (neighbour) & $k{=}2$ & 29.8 [25.2, 33.6] & 7.15 \\
SanSi & ask (neighbour) & $k{=}3$ & 32.1 [25.9, 38.2] & 10.73 \\
SanSi & ask (neighbour) & $k{=}4$ & 32.1 [25.5, 38.2] & 14.30 \\
SanSi & ask (neighbour) & $k{=}6$ & 34.7 [29.8, 39.3] & 21.45 \\
SanSi & ask (neighbour) & $k{=}8$ & 36.1 [31.4, 40.5] & 28.60 \\
SanSi & ask (map) & $k{=}1$ & 33.8 [27.4, 39.1] & 55.51 \\
SanSi & ask (map) & $k{=}2$ & 40.3 [34.4, 46.2] & 111.03 \\
SanSi & ask (map) & $k{=}3$ & 61.1 [56.4, 67.7] & 166.54 \\
SanSi & ask (map) & $k{=}4$ & 62.2 [54.4, 70.1] & 222.06 \\
SanSi & ask (map) & $k{=}6$ & 60.2 [49.2, 71.1] & 333.08 \\
SanSi & ask (map) & $k{=}8$ & 61.1 [54.7, 67.5] & 444.11 \\
SanSi & gold + ask (local) & $k{=}1$ & 76.1 [69.8, 83.4] & 0.00 \\
SanSi & gold + ask (map) & $k{=}1$ & 100.0 [100.0, 100.0] & 0.00 \\
Ouro-1.4B & direct & $k{=}1$ & 27.6 [22.9, 32.2] & 0.81 \\
Ouro-1.4B & direct & $k{=}2$ & 27.6 [22.8, 32.3] & 1.62 \\
Ouro-1.4B & direct & $k{=}4$ & 30.7 [28.4, 32.8] & 3.23 \\
Ouro-1.4B & direct & $k{=}8$ & 29.3 [24.2, 34.4] & 6.47 \\
Ouro-1.4B & facts-in-state & $k{=}1$ & 26.4 [22.2, 31.1] & 1.02 \\
Ouro-1.4B & facts-in-state & $k{=}8$ & 28.4 [22.3, 33.7] & 8.17 \\
Ouro-1.4B & ask-in-state & $k{=}1$ & 28.4 [22.9, 34.4] & 27.57 \\
Ouro-1.4B & ask-in-state & $k{=}8$ & 28.4 [22.1, 34.1] & 34.69 \\
Ouro-1.4B & ask (local) & $k{=}1$ & 32.4 [26.4, 38.0] & 3.32 \\
Ouro-1.4B & ask (local) & $k{=}2$ & 32.1 [26.9, 37.1] & 6.64 \\
Ouro-1.4B & ask (local) & $k{=}4$ & 32.4 [26.8, 37.9] & 13.28 \\
Ouro-1.4B & ask (local) & $k{=}8$ & 27.6 [22.9, 31.5] & 26.55 \\
Ouro-1.4B & ask (neighbour) & $k{=}1$ & 30.7 [26.8, 34.6] & 3.42 \\
Ouro-1.4B & ask (neighbour) & $k{=}2$ & 26.4 [20.5, 32.6] & 6.84 \\
Ouro-1.4B & ask (neighbour) & $k{=}4$ & 29.5 [24.7, 34.0] & 13.68 \\
Ouro-1.4B & ask (neighbour) & $k{=}8$ & 35.2 [31.2, 38.8] & 27.36 \\
Ouro-1.4B & ask (map) & $k{=}1$ & 35.2 [29.3, 41.7] & 53.10 \\
Ouro-1.4B & ask (map) & $k{=}2$ & 34.4 [29.1, 40.1] & 106.21 \\
Ouro-1.4B & ask (map) & $k{=}4$ & 36.1 [30.2, 41.3] & 212.41 \\
Ouro-1.4B & ask (map) & $k{=}8$ & 34.7 [28.8, 39.7] & 424.83 \\
Ouro-1.4B & gold + ask (local) & $k{=}1$ & 76.1 [69.8, 82.7] & 0.00 \\
Ouro-1.4B & gold + ask (map) & $k{=}1$ & 100.0 [100.0, 100.0] & 0.00 \\
Qwen3-0.6B & direct & $k{=}1$ & 29.0 [23.4, 34.5] & 0.26 \\
Qwen3-0.6B & facts-in-state & $k{=}1$ & 30.7 [26.3, 34.4] & 0.33 \\
Qwen3-0.6B & ask-in-state & $k{=}1$ & 30.7 [26.2, 34.7] & 1.39 \\
Qwen3-0.6B & ask (local) & $k{=}1$ & 32.4 [26.8, 37.9] & 1.06 \\
Qwen3-0.6B & ask (neighbour) & $k{=}1$ & 28.1 [23.0, 34.2] & 1.09 \\
Qwen3-0.6B & ask (map) & $k{=}1$ & 39.2 [33.9, 45.8] & 16.97 \\
Qwen3-0.6B & gold + ask (local) & $k{=}1$ & 76.1 [69.8, 83.0] & 0.00 \\
Qwen3-0.6B & gold + ask (map) & $k{=}1$ & 100.0 [100.0, 100.0] & 0.00 \\
Qwen3-1.7B & direct & $k{=}1$ & 29.0 [23.0, 34.4] & 0.83 \\
Qwen3-1.7B & facts-in-state & $k{=}1$ & 36.9 [29.8, 43.2] & 1.05 \\
Qwen3-1.7B & ask-in-state & $k{=}1$ & 31.5 [24.4, 39.0] & 4.46 \\
Qwen3-1.7B & ask (local) & $k{=}1$ & 33.2 [27.4, 38.6] & 3.40 \\
Qwen3-1.7B & ask (neighbour) & $k{=}1$ & 31.0 [27.6, 35.4] & 3.50 \\
Qwen3-1.7B & ask (map) & $k{=}1$ & 28.1 [23.0, 33.1] & 54.30 \\
Qwen3-1.7B & gold + ask (local) & $k{=}1$ & 76.1 [69.8, 82.8] & 0.00 \\
Qwen3-1.7B & gold + ask (map) & $k{=}1$ & 100.0 [100.0, 100.0] & 0.00 \\
Qwen3-1.7B & think & 0 tok. & 27.0 [20.3, 34.0] & 0.88 \\
Qwen3-1.7B & think & 128 tok. & 27.6 [21.7, 32.4] & 1.24 \\
Qwen3-1.7B & think & 256 tok. & 27.0 [22.5, 31.1] & 1.60 \\
Qwen3-1.7B & think & 512 tok. & 27.3 [22.1, 32.2] & 2.33 \\
Qwen3-1.7B & think & 1024 tok. & 28.7 [21.6, 33.9] & 3.77 \\
SanSi, first wording & direct & $k{=}1$ & 25.6 [20.5, 31.2] & 0.85 \\
SanSi, first wording & direct & $k{=}2$ & 24.8 [22.7, 27.6] & 1.69 \\
SanSi, first wording & direct & $k{=}3$ & 27.3 [20.5, 33.3] & 2.54 \\
SanSi, first wording & direct & $k{=}4$ & 29.8 [22.7, 35.4] & 3.38 \\
SanSi, first wording & direct & $k{=}5$ & 29.8 [22.7, 35.4] & 4.23 \\
SanSi, first wording & direct & $k{=}6$ & 29.8 [22.7, 34.4] & 5.07 \\
SanSi, first wording & direct & $k{=}7$ & 29.8 [20.5, 35.4] & 5.92 \\
SanSi, first wording & direct & $k{=}8$ & 26.4 [18.2, 33.3] & 6.76 \\
SanSi, first wording & facts-in-state & $k{=}1$ & 9.9 [3.4, 18.2] & 1.07 \\
SanSi, first wording & facts-in-state & $k{=}8$ & 73.6 [59.1, 86.2] & 8.54 \\
SanSi, first wording & ask-in-state & $k{=}1$ & 29.8 [24.1, 36.4] & 28.82 \\
SanSi, first wording & ask-in-state & $k{=}8$ & 29.8 [20.5, 39.6] & 36.26 \\
SanSi, first wording & ask (local) & $k{=}1$ & 30.6 [20.5, 39.6] & 3.47 \\
SanSi, first wording & ask (local) & $k{=}2$ & 30.6 [20.5, 39.6] & 6.94 \\
SanSi, first wording & ask (local) & $k{=}3$ & 35.5 [27.6, 45.8] & 10.41 \\
SanSi, first wording & ask (local) & $k{=}4$ & 37.2 [31.0, 43.8] & 13.88 \\
SanSi, first wording & ask (local) & $k{=}5$ & 30.6 [22.7, 39.6] & 17.35 \\
SanSi, first wording & ask (local) & $k{=}6$ & 30.6 [20.5, 41.7] & 20.82 \\
SanSi, first wording & ask (local) & $k{=}7$ & 31.4 [20.5, 41.7] & 24.29 \\
SanSi, first wording & ask (local) & $k{=}8$ & 31.4 [20.5, 41.7] & 27.76 \\
SanSi, first wording & ask (neighbour) & $k{=}1$ & 33.9 [22.7, 45.8] & 3.58 \\
SanSi, first wording & ask (neighbour) & $k{=}2$ & 28.9 [17.2, 39.6] & 7.15 \\
SanSi, first wording & ask (neighbour) & $k{=}3$ & 30.6 [18.2, 41.7] & 10.73 \\
SanSi, first wording & ask (neighbour) & $k{=}4$ & 29.8 [15.9, 41.7] & 14.30 \\
SanSi, first wording & ask (neighbour) & $k{=}5$ & 33.1 [23.0, 45.8] & 17.88 \\
SanSi, first wording & ask (neighbour) & $k{=}6$ & 34.7 [22.7, 43.8] & 21.45 \\
SanSi, first wording & ask (neighbour) & $k{=}7$ & 34.7 [25.0, 43.8] & 25.03 \\
SanSi, first wording & ask (neighbour) & $k{=}8$ & 35.5 [25.0, 43.8] & 28.60 \\
SanSi, first wording & ask (map) & $k{=}1$ & 33.1 [20.8, 48.3] & 55.51 \\
SanSi, first wording & ask (map) & $k{=}2$ & 46.3 [34.1, 54.2] & 111.03 \\
SanSi, first wording & ask (map) & $k{=}3$ & 59.5 [54.5, 62.5] & 166.54 \\
SanSi, first wording & ask (map) & $k{=}4$ & 66.9 [63.6, 75.9] & 222.06 \\
SanSi, first wording & ask (map) & $k{=}5$ & 69.4 [63.6, 75.9] & 277.57 \\
SanSi, first wording & ask (map) & $k{=}6$ & 69.4 [61.4, 79.3] & 333.08 \\
SanSi, first wording & ask (map) & $k{=}7$ & 69.4 [56.8, 79.3] & 388.60 \\
SanSi, first wording & ask (map) & $k{=}8$ & 65.3 [56.8, 72.4] & 444.11 \\
SanSi, first wording & gold + ask (local) & $k{=}1$ & 78.5 [65.9, 89.7] & 0.00 \\
SanSi, first wording & gold + ask (map) & $k{=}1$ & 100.0 [100.0, 100.0] & 0.00 \\
Ouro-1.4B-Thinking & think & 4 steps, 0 tok. & 24.0 [20.5, 29.2] & 3.65 \\
Ouro-1.4B-Thinking & think & 4 steps, 128 tok. & 28.9 [22.9, 34.5] & 5.02 \\
Ouro-1.4B-Thinking & think & 4 steps, 256 tok. & 25.6 [20.8, 29.5] & 6.38 \\
Ouro-1.4B-Thinking & think & 4 steps, 512 tok. & 28.9 [27.1, 34.5] & 9.11 \\
Ouro-1.4B-Thinking & think & 4 steps, 1024 tok. & 29.8 [27.1, 34.5] & 14.58 \\
Ouro-1.4B-Thinking & think & 1 steps, 0 tok. & 28.9 [18.8, 37.9] & 0.91 \\
Ouro-1.4B-Thinking & think & 2 steps, 0 tok. & 24.0 [20.8, 27.3] & 1.82 \\
Ouro-1.4B-Thinking & think & 3 steps, 0 tok. & 23.1 [20.5, 27.1] & 2.74 \\
\midrule
\multicolumn{5}{l}{\emph{Rule composition}} \\
SanSi & direct & $k{=}1$ & 47.7 [43.8, 51.8] & 0.74 \\
SanSi & direct & $k{=}2$ & 66.7 [63.0, 70.3] & 1.48 \\
SanSi & direct & $k{=}3$ & 67.3 [63.3, 71.2] & 2.22 \\
SanSi & direct & $k{=}4$ & 70.0 [66.3, 73.8] & 2.96 \\
SanSi & direct & $k{=}6$ & 69.7 [66.0, 73.2] & 4.43 \\
SanSi & direct & $k{=}8$ & 68.2 [64.3, 71.7] & 5.91 \\
SanSi & facts-in-state & $k{=}1$ & 69.8 [66.2, 73.7] & 0.91 \\
SanSi & facts-in-state & $k{=}8$ & 89.0 [86.3, 91.5] & 7.26 \\
SanSi & ask-in-state & $k{=}1$ & 69.7 [65.8, 73.2] & 19.51 \\
SanSi & ask-in-state & $k{=}8$ & 88.7 [86.0, 91.2] & 25.86 \\
SanSi & ask & $k{=}1$ & 58.7 [54.8, 62.5] & 1.17 \\
SanSi & ask & $k{=}2$ & 93.7 [91.5, 95.7] & 3.14 \\
SanSi & ask & $k{=}3$ & 99.2 [98.3, 99.8] & 4.86 \\
SanSi & ask & $k{=}4$ & 99.5 [98.8, 100.0] & 6.48 \\
SanSi & ask & $k{=}6$ & 99.3 [98.7, 99.8] & 9.71 \\
SanSi & ask & $k{=}8$ & 99.2 [98.3, 99.8] & 12.93 \\
SanSi & gold answers + code & $k{=}1$ & 100.0 [100.0, 100.0] & 0.00 \\
Ouro-1.4B & direct & $k{=}1$ & 16.3 [13.3, 19.2] & 0.71 \\
Ouro-1.4B & direct & $k{=}2$ & 18.5 [15.3, 21.7] & 1.41 \\
Ouro-1.4B & direct & $k{=}4$ & 34.7 [30.8, 38.2] & 2.83 \\
Ouro-1.4B & direct & $k{=}8$ & 26.5 [23.2, 30.2] & 5.65 \\
Ouro-1.4B & facts-in-state & $k{=}1$ & 16.3 [13.5, 19.2] & 0.87 \\
Ouro-1.4B & facts-in-state & $k{=}8$ & 40.2 [36.5, 44.2] & 6.94 \\
Ouro-1.4B & ask-in-state & $k{=}1$ & 15.8 [13.0, 18.8] & 18.66 \\
Ouro-1.4B & ask-in-state & $k{=}8$ & 26.3 [23.0, 29.7] & 24.73 \\
Ouro-1.4B & ask & $k{=}1$ & 27.2 [23.7, 30.8] & 1.79 \\
Ouro-1.4B & ask & $k{=}2$ & 20.0 [16.8, 23.3] & 1.11 \\
Ouro-1.4B & ask & $k{=}4$ & 21.8 [18.7, 25.2] & 2.49 \\
Ouro-1.4B & ask & $k{=}8$ & 25.8 [22.5, 29.5] & 7.41 \\
Ouro-1.4B & gold answers + code & $k{=}1$ & 100.0 [100.0, 100.0] & 0.00 \\
Qwen3-0.6B & direct & $k{=}1$ & 23.7 [20.3, 27.0] & 0.22 \\
Qwen3-0.6B & facts-in-state & $k{=}1$ & 41.2 [37.2, 45.2] & 0.27 \\
Qwen3-0.6B & ask-in-state & $k{=}1$ & 24.5 [21.0, 28.0] & 0.95 \\
Qwen3-0.6B & ask & $k{=}1$ & 24.2 [21.0, 27.8] & 0.20 \\
Qwen3-0.6B & gold answers + code & $k{=}1$ & 100.0 [100.0, 100.0] & 0.00 \\
Qwen3-1.7B & direct & $k{=}1$ & 29.2 [25.7, 32.7] & 0.70 \\
Qwen3-1.7B & facts-in-state & $k{=}1$ & 64.3 [60.5, 68.2] & 0.87 \\
Qwen3-1.7B & ask-in-state & $k{=}1$ & 60.3 [56.5, 64.2] & 3.05 \\
Qwen3-1.7B & ask & $k{=}1$ & 90.8 [88.5, 93.0] & 1.59 \\
Qwen3-1.7B & gold answers + code & $k{=}1$ & 100.0 [100.0, 100.0] & 0.00 \\
Qwen3-1.7B & think & 0 tok. & 29.8 [26.5, 33.5] & 0.76 \\
Qwen3-1.7B & think & 128 tok. & 48.3 [44.5, 52.3] & 1.12 \\
Qwen3-1.7B & think & 256 tok. & 75.7 [72.3, 79.2] & 1.48 \\
Qwen3-1.7B & think & 512 tok. & 84.7 [81.8, 87.5] & 2.15 \\
Qwen3-1.7B & think & 1024 tok. & 88.2 [85.5, 90.7] & 3.03 \\
SanSi, first wording & direct & $k{=}1$ & 50.0 [43.0, 56.5] & 0.74 \\
SanSi, first wording & direct & $k{=}2$ & 70.0 [63.5, 77.0] & 1.48 \\
SanSi, first wording & direct & $k{=}3$ & 70.0 [63.5, 76.0] & 2.22 \\
SanSi, first wording & direct & $k{=}4$ & 74.0 [67.0, 79.5] & 2.96 \\
SanSi, first wording & direct & $k{=}5$ & 73.0 [66.5, 79.0] & 3.70 \\
SanSi, first wording & direct & $k{=}6$ & 72.5 [66.5, 79.0] & 4.43 \\
SanSi, first wording & direct & $k{=}7$ & 72.5 [66.0, 78.0] & 5.17 \\
SanSi, first wording & direct & $k{=}8$ & 71.5 [65.0, 77.5] & 5.91 \\
SanSi, first wording & facts-in-state & $k{=}1$ & 68.0 [61.0, 74.0] & 0.91 \\
SanSi, first wording & facts-in-state & $k{=}8$ & 89.5 [85.0, 93.5] & 7.26 \\
SanSi, first wording & ask-in-state & $k{=}1$ & 68.0 [61.5, 74.5] & 19.52 \\
SanSi, first wording & ask-in-state & $k{=}8$ & 89.5 [85.0, 93.5] & 25.88 \\
SanSi, first wording & ask & $k{=}1$ & 57.0 [50.5, 63.5] & 1.14 \\
SanSi, first wording & ask & $k{=}2$ & 93.0 [89.0, 96.0] & 3.15 \\
SanSi, first wording & ask & $k{=}3$ & 99.5 [98.5, 100.0] & 4.88 \\
SanSi, first wording & ask & $k{=}4$ & 100.0 [100.0, 100.0] & 6.51 \\
SanSi, first wording & ask & $k{=}5$ & 100.0 [100.0, 100.0] & 8.14 \\
SanSi, first wording & ask & $k{=}6$ & 99.5 [98.5, 100.0] & 9.75 \\
SanSi, first wording & ask & $k{=}7$ & 99.5 [98.0, 100.0] & 11.37 \\
SanSi, first wording & ask & $k{=}8$ & 99.5 [98.0, 100.0] & 13.00 \\
SanSi, first wording & gold answers + code & $k{=}1$ & 100.0 [100.0, 100.0] & 0.00 \\
Ouro-1.4B-Thinking & think & 4 steps, 0 tok. & 64.5 [58.0, 71.5] & 3.30 \\
Ouro-1.4B-Thinking & think & 4 steps, 128 tok. & 71.5 [65.5, 77.5] & 4.66 \\
Ouro-1.4B-Thinking & think & 4 steps, 256 tok. & 87.5 [83.0, 91.5] & 5.94 \\
Ouro-1.4B-Thinking & think & 4 steps, 512 tok. & 93.5 [90.0, 96.5] & 7.08 \\
Ouro-1.4B-Thinking & think & 4 steps, 1024 tok. & 95.5 [92.5, 98.0] & 7.48 \\
Ouro-1.4B-Thinking & think & 1 steps, 0 tok. & 25.0 [19.5, 31.5] & 0.82 \\
Ouro-1.4B-Thinking & think & 2 steps, 0 tok. & 55.0 [48.0, 62.0] & 1.65 \\
Ouro-1.4B-Thinking & think & 3 steps, 0 tok. & 61.0 [54.0, 68.0] & 2.47 \\
\midrule
\multicolumn{5}{l}{\emph{Containment chains}} \\
SanSi & direct & $k{=}1$ & 51.9 [47.6, 55.9] & 0.41 \\
SanSi & direct & $k{=}2$ & 54.4 [50.6, 58.9] & 0.81 \\
SanSi & direct & $k{=}3$ & 60.7 [56.5, 65.0] & 1.22 \\
SanSi & direct & $k{=}4$ & 64.6 [60.6, 68.5] & 1.63 \\
SanSi & direct & $k{=}6$ & 66.1 [62.2, 70.0] & 2.44 \\
SanSi & direct & $k{=}8$ & 65.6 [61.5, 69.3] & 3.25 \\
SanSi & facts-in-state & $k{=}1$ & 56.7 [52.6, 60.7] & 0.52 \\
SanSi & facts-in-state & $k{=}8$ & 79.1 [75.7, 82.8] & 4.15 \\
SanSi & ask-in-state & $k{=}1$ & 55.0 [51.1, 59.1] & 17.34 \\
SanSi & ask-in-state & $k{=}8$ & 75.9 [72.2, 79.6] & 20.92 \\
SanSi & ask & $k{=}1$ & 48.3 [44.1, 52.8] & 1.52 \\
SanSi & ask & $k{=}2$ & 67.0 [63.0, 71.1] & 3.84 \\
SanSi & ask & $k{=}3$ & 81.1 [77.6, 84.4] & 6.15 \\
SanSi & ask & $k{=}4$ & 85.9 [83.0, 88.9] & 8.40 \\
SanSi & ask & $k{=}6$ & 85.7 [82.8, 88.9] & 12.62 \\
SanSi & ask & $k{=}8$ & 84.3 [81.3, 87.4] & 16.83 \\
SanSi & gold answers + code & $k{=}1$ & 100.0 [100.0, 100.0] & 0.00 \\
Ouro-1.4B & direct & $k{=}1$ & 21.9 [18.5, 25.4] & 0.39 \\
Ouro-1.4B & direct & $k{=}2$ & 26.5 [23.0, 30.2] & 0.78 \\
Ouro-1.4B & direct & $k{=}4$ & 38.7 [34.8, 43.0] & 1.55 \\
Ouro-1.4B & direct & $k{=}8$ & 44.4 [40.0, 48.7] & 3.11 \\
Ouro-1.4B & facts-in-state & $k{=}1$ & 35.6 [31.7, 39.4] & 0.50 \\
Ouro-1.4B & facts-in-state & $k{=}8$ & 80.0 [76.8, 83.3] & 3.97 \\
Ouro-1.4B & ask-in-state & $k{=}1$ & 25.7 [21.9, 29.1] & 9.02 \\
Ouro-1.4B & ask-in-state & $k{=}8$ & 43.1 [38.9, 47.4] & 12.20 \\
Ouro-1.4B & ask & $k{=}1$ & 10.9 [8.3, 13.7] & 0.90 \\
Ouro-1.4B & ask & $k{=}2$ & 18.5 [15.4, 21.9] & 1.87 \\
Ouro-1.4B & ask & $k{=}4$ & 37.6 [33.3, 41.5] & 4.90 \\
Ouro-1.4B & ask & $k{=}8$ & 23.5 [19.8, 27.0] & 8.57 \\
Ouro-1.4B & gold answers + code & $k{=}1$ & 100.0 [100.0, 100.0] & 0.00 \\
Qwen3-0.6B & direct & $k{=}1$ & 28.3 [24.8, 32.4] & 0.12 \\
Qwen3-0.6B & gold answers + code & $k{=}1$ & 100.0 [100.0, 100.0] & 0.00 \\
Qwen3-0.6B & facts-in-state & $k{=}1$ & 35.8 [31.1, 40.8] & 0.15 \\
Qwen3-0.6B & ask-in-state & $k{=}1$ & 28.1 [23.6, 32.5] & 0.50 \\
Qwen3-0.6B & ask & $k{=}1$ & 15.8 [11.9, 19.4] & 0.36 \\
Qwen3-1.7B & direct & $k{=}1$ & 50.0 [45.7, 54.3] & 0.38 \\
Qwen3-1.7B & facts-in-state & $k{=}1$ & 69.6 [65.9, 73.3] & 0.49 \\
Qwen3-1.7B & ask-in-state & $k{=}1$ & 51.7 [47.2, 55.9] & 1.70 \\
Qwen3-1.7B & ask & $k{=}1$ & 47.8 [43.3, 51.9] & 1.25 \\
Qwen3-1.7B & gold answers + code & $k{=}1$ & 100.0 [100.0, 100.0] & 0.00 \\
Qwen3-1.7B & think & 0 tok. & 49.6 [45.7, 54.3] & 0.44 \\
Qwen3-1.7B & think & 128 tok. & 52.0 [47.8, 56.1] & 0.80 \\
Qwen3-1.7B & think & 256 tok. & 64.3 [60.0, 68.0] & 1.15 \\
Qwen3-1.7B & think & 512 tok. & 86.9 [84.1, 89.6] & 1.74 \\
Qwen3-1.7B & think & 1024 tok. & 95.6 [93.7, 97.2] & 2.44 \\
SanSi, first wording & direct & $k{=}1$ & 52.8 [45.6, 59.5] & 0.41 \\
SanSi, first wording & direct & $k{=}2$ & 52.8 [46.1, 60.0] & 0.81 \\
SanSi, first wording & direct & $k{=}3$ & 58.3 [51.7, 65.6] & 1.22 \\
SanSi, first wording & direct & $k{=}4$ & 64.4 [57.8, 71.1] & 1.62 \\
SanSi, first wording & direct & $k{=}5$ & 65.6 [58.3, 72.2] & 2.03 \\
SanSi, first wording & direct & $k{=}6$ & 67.8 [60.5, 73.9] & 2.44 \\
SanSi, first wording & direct & $k{=}7$ & 67.2 [60.0, 73.9] & 2.84 \\
SanSi, first wording & direct & $k{=}8$ & 66.7 [60.0, 73.3] & 3.25 \\
SanSi, first wording & facts-in-state & $k{=}1$ & 58.9 [52.2, 67.2] & 0.52 \\
SanSi, first wording & facts-in-state & $k{=}8$ & 81.7 [76.1, 87.2] & 4.14 \\
SanSi, first wording & ask-in-state & $k{=}1$ & 52.8 [46.1, 60.0] & 18.10 \\
SanSi, first wording & ask-in-state & $k{=}8$ & 70.6 [63.3, 77.2] & 21.74 \\
SanSi, first wording & ask & $k{=}1$ & 33.9 [27.2, 41.1] & 1.45 \\
SanSi, first wording & ask & $k{=}2$ & 17.8 [12.8, 23.9] & 4.26 \\
SanSi, first wording & ask & $k{=}3$ & 27.8 [21.1, 34.4] & 6.61 \\
SanSi, first wording & ask & $k{=}4$ & 30.0 [23.3, 36.1] & 8.54 \\
SanSi, first wording & ask & $k{=}5$ & 34.4 [27.2, 41.1] & 10.53 \\
SanSi, first wording & ask & $k{=}6$ & 33.9 [27.2, 41.1] & 12.93 \\
SanSi, first wording & ask & $k{=}7$ & 34.4 [27.2, 41.1] & 15.33 \\
SanSi, first wording & ask & $k{=}8$ & 34.4 [27.2, 41.1] & 17.58 \\
SanSi, first wording & gold answers + code & $k{=}1$ & 100.0 [100.0, 100.0] & 0.00 \\
Ouro-1.4B-Thinking & think & 4 steps, 0 tok. & 53.9 [46.7, 61.1] & 1.98 \\
Ouro-1.4B-Thinking & think & 4 steps, 128 tok. & 60.0 [53.3, 67.2] & 3.34 \\
Ouro-1.4B-Thinking & think & 4 steps, 256 tok. & 80.0 [73.9, 85.6] & 4.51 \\
Ouro-1.4B-Thinking & think & 4 steps, 512 tok. & 96.7 [93.9, 98.9] & 5.80 \\
Ouro-1.4B-Thinking & think & 4 steps, 1024 tok. & 97.8 [95.6, 99.4] & 6.42 \\
Ouro-1.4B-Thinking & think & 1 steps, 0 tok. & 40.0 [33.9, 47.2] & 0.49 \\
Ouro-1.4B-Thinking & think & 2 steps, 0 tok. & 45.6 [38.3, 52.8] & 0.99 \\
Ouro-1.4B-Thinking & think & 3 steps, 0 tok. & 53.3 [45.6, 60.6] & 1.48 \\
\bottomrule
\end{longtable}
}

\section{Detailed results of Section 4}
\label{app:numbers}

This appendix gives the numbers behind the results of \Cref{sec:results}, in the order of its subsections. All accuracies are pooled over three seeds unless stated otherwise.

\subsection{Reading and combining}

To tell reading from combining, we ask the decision model each fact that a decision depends on as a sub-question of its own, and we write the true facts into the state and let it decide (facts-in-state). \Cref{fig:reading} shows both against the loop budget. Reading single facts improves steeply with loops and comes close to perfect: rule conditions from \NProbeRulesA\% to \NProbeRulesH\%, links of a chain from \NProbeChainContA\% to \NProbeChainContH\%, cells of the FrozenLake map from \NProbeCellFourA\% to \NProbeCellFourH\%. Combining does not: with every true fact in its state, SanSi's decision also improves with loops, but stops at \NCompFactsH\% on the rule task and \NChainFactsH\% on the chains, and on FrozenLake it peaks at \NFLfourFactsC\% at three loops and falls to \NFLfourFactsH\% by eight (at one loop it takes the move with the most holes, \Cref{app:fl}). A sub-question that itself combines facts behaves like a decision: the number of holes among the three cells a move may land on, a combination of three lookups, is answered correctly only \NProbeHolesFourH\% of the time at eight loops.

The same split classifies the errors of each decision (\Cref{fig:transitions}). An error is a \emph{composition} error if the model, asked each sub-question on its own at the same loop budget, answers all of them correctly (a rule condition, or a link of the target's chain), and a \emph{reading} error otherwise. At one loop, \NCompTransOneCompose\% of the decisions on the rule task are composition errors, the failure called reading right and acting wrong in \Cref{sec:errors}, and \NCompTransOneRead\% are reading errors; on the chains reading errors dominate (\NChainTransOneRead\%, against \NChainTransOneCompose\%). Following each decision to eight loops, and then to ask, shows which remedy repairs which kind. \Cref{app:examples} follows one decision of each task through the remedies.

\subsection{Loop to read}

On the rule task loops remove the reading errors, from \NCompTransOneRead\% of the decisions at one loop to \NCompTransEightRead\% at eight, but not the errors of combining (\Cref{fig:transitions}). They repair about half of the one-loop errors of either kind (\NCompTransFixEightCompose\% of the composition errors, \NCompTransFixEightRead\% of the reading errors); a decision whose conditions loops repair is otherwise still wrong, now as a composition error, so that composition errors grow from \NCompTransOneCompose\% to \NCompTransEightCompose\% of the decisions. What they remove is the choice of a rule whose condition is false. At one loop SanSi takes the action of a rule whose condition is false in \NCompNoneFalseRuleA\% of the decisions in which no rule holds; at eight loops it never does. The combination itself remains (\Cref{fig:depth}a). The model still takes a later rule that also holds, and when no rule holds it chooses, in \NCompNoneDecoyH\% of these decisions, an action suggested by a true distractor fact instead of the default, so that its accuracy there is \NCompLoopHNone\%, against \NCompLoopHOne\% when the first rule holds; loop saturates at \NCompLoopBest\%. On the chains loops add a few serial steps (\Cref{fig:depth}b). They repair \NChainTransFixEightCompose\% of the composition errors and \NChainTransFixEightRead\% of the reading errors, and half of the errors left at eight loops are links still misread (\NChainTransEightRead\% of the decisions). Two links are followed correctly in \NChainLoopAhopsB\% of the decisions at $k=1$ and \NChainLoopHhopsB\% at $k=8$, three in \NChainLoopAhopsC\% and \NChainLoopHhopsC\%, but beyond three links extra loops no longer help (\NChainLoopHhopsF\% at six links, against \NChainLoopAhopsF\% at $k=1$). On FrozenLake loops hurt. On $4{\times}4$ maps accuracy falls from \NFLfourLoopA\% at $k=1$ to \NFLfourLoopH\% at $k=8$, below the chance level of \NFLfourChance\%, because with more loops the model settles, with growing confidence, on ``down'', the direction of the goal's row (\NFLfourDownA\% of the decisions at $k=1$, \NFLfourDownH\% at $k=8$), which is exactly the move that the slippery ice punishes; with the true hole counts in its state, the same pull lowers its accuracy after three loops (\Cref{fig:reading}b, \Cref{app:fl}). The gain from loops does not come from decision training alone: Ouro-1.4B, the same backbone without it, also gains from looping on the chains (from \NChainOuroLoopA\% to \NChainOuroLoopH\%) and on ALFWorld (from \XAlfOuroA\% to \XAlfOuroD\% at $k=4$). What loops add for reading is depth, which a one-pass model of the same cost has in part: Qwen3-1.7B reads all four rule conditions correctly in \NCompReadAllQwenLarge\% of the decisions, against \NCompReadAllOne\% for SanSi at one loop, but every link of a chain in only \NChainReadAllQwenLarge\%, against \NChainReadAllOne\%.

\subsection{Decompose to combine}

A decomposition leaves the model only the reading, and where reading is reliable it repairs the combination. On the rule task ask reaches \NCompAskH\%. It repairs every composition error left at eight loops (\Cref{fig:transitions}): these decisions have every condition read correctly at eight loops, and the procedure of ask applies the rules exactly to them. This is more than writing the facts into the state achieves: given every true fact, each of the three looped models still decides worse than ask with its own answers, for SanSi \NCompFactsH\% against \NCompAskH\% (\Cref{tab:models}), and reasoning in tokens reaches \NCompThinkMax\%. Describing the procedure in the state raises SanSi's eight-loop decision only to \CtlCompLoopAlgo\%, and the conditions must be asked one per call: judged all at once in one generation, they give the composer less (\Cref{app:controls}). On the chains the procedure follows the links one sub-question at a time; it is nearly exact up to three links and declines after (\NChainAskHhopsF\% at six), because the links of long chains are misread more often. Ask again repairs every composition error left at eight loops, but only \NChainTransFixAskRead\% of the decisions with a link still misread (\Cref{fig:transitions}). Here the procedure matters less: SanSi-2.6B and Lev-1.4B, given the true links, decide better than ask with their own answers, so the errors of ask come from reading the links.

A decomposition works only if every sub-question is a lookup that the model can answer. On FrozenLake, asking for the hole counts around each move reaches \NFLfourLocalH\%, because each count is itself a combination. Asking for every cell by its row and column, and leaving all of the planning to value iteration, chooses an optimal move in \NFLfourAskBest\% of the decisions on $4{\times}4$ maps, but only \NFLeightAskH\% on $8{\times}8$ maps (\Cref{tab:main}; whole episodes in \Cref{app:policy}). This accuracy is the solver's, and reading is not what fails: value iteration on the map as Qwen3-1.7B copies it in one generation is right in \CtlFLfourExtract\%, at \CtlFLfourExtractCost{} TFLOPs per decision against \NFLfourAskCostH{} for ask (map) at eight loops (\Cref{app:controls}). A map written out in the state is thus read far more cheaply in one generation than one cell per call. ALFWorld, whose decisions mix the three kinds of combination, shows the same in text (\Cref{app:alfworld}): asking about the agent's situation reaches \XAlfAskStateH\%, below the \XAlfLoopH\% of the direct decision, because where the agent is must be inferred from the latest of many moves, whereas asking for the same facts at fixed places in the text reaches \XAlfAskLookupD\% at four loops. The procedures need not be written by hand: a strong language model writes ones nearly as good from three solved examples and a description of what the model reads reliably (\Cref{app:auto}).

A decomposition does not need every fact read correctly, only those its composer is sensitive to: ask (map) is right in \AccFLFourObsH\% of the decisions on $4{\times}4$ maps although the whole map is read correctly only \AccFLFourNaiveH\% of the time, whereas on the chains most misread links send the walk to a wrong room (\Cref{app:accounting}).

\subsection{Think to chain}

SanSi reads its answer from a classifier and cannot generate text, so we reason in tokens with Qwen3-1.7B, a model of the same size whose direct decision is as accurate as SanSi's one-loop decision on the chains (\NChainQwenLarge\% and \NChainLoopA\%). The difference between the two is not only one of models: within Ouro-1.4B-Thinking, on the decisions of seed 0, looping without thinking stops at \NOTChainLoopUFour\% on the chains and \NOTCompLoopUFour\% on the rules at four steps, whereas 512 thinking tokens reach \NOTChainThinkFiveTwelve\% and \NOTCompThinkFiveTwelve\% (\Cref{fig:samemodel}, \Cref{app:samemodel}). Reasoning in tokens is the most accurate condition on long serial paths: \NChainThinkMax\% on the chains, where unlike loop and ask it keeps its accuracy as the chain grows (\NChainThinkhopsF\% at six links, \Cref{fig:depth}b), and \XAlfThinkE\% on ALFWorld, against \NChainAskH\% and \XAlfAskLookupH\% for ask. Within our budgets it does not plan: on FrozenLake it stays at \NFLfourThinkMax\%, and the larger Qwen3-8B, on the maps of seed 0, at \XThinkEightFLfourMax\%. With value iteration described in its state it reaches \CtlFLfourThinkAlgo\%, but none of its thoughts ends within 1024 tokens, nor within 4096 on \CtlLongN{} decisions of seed 0 (\Cref{app:controls}). Value iteration in text needs more tokens than we allow, so this bounds the budget, not the model. In FLOPs it is cheap where it works (\NChainThinkFiveTwelve\% on the chains with 512 tokens at \NChainThinkFiveTwelveCost{} TFLOPs, against \NChainLoopD\% for four loops at a similar cost), but tokens are generated one after another: one decision at a time on our hardware, thinking for up to 1024 tokens takes \NLatChainThinkE{} seconds per decision on the chains, against \NLatChainLoopH{} seconds for SanSi's decision at eight loops and \NLatChainAskH{} for its ask (\Cref{app:latency}).

\subsection{Matched compute}

\Cref{fig:pareto} places every condition on one compute axis, and \Cref{tab:main} lists the accuracies, grouped by where the facts are combined. Budgets are discrete, so we compare conditions at the budgets whose costs are closest, with paired tests (\Cref{app:paired}). The findings above hold at matched compute. On the rule task a decomposition asked at two loops costs \NCompAskCostB{} TFLOPs and reaches \NCompAskB\%, whereas the direct decision at four loops costs about the same (\NCompLoopCostD{} TFLOPs) and reaches \NCompLoopD\%. On the chains loop is more accurate than ask up to eight loops, which cost at most \NChainLoopCostH{} TFLOPs, and ask moves ahead only beyond, reaching \NChainAskD\% at \NChainAskCostD{} TFLOPs. On FrozenLake, asking for the map costs \NFLfourAskOverLoop{} times as much as the eight-loop decision on $4{\times}4$ maps. These costs charge every sub-question for the full state; a model that caches the state pays for it once, and ask on the rule task then costs the same as the direct decision at the same loop budget (\Cref{app:prefix}). On ALFWorld this sharing decides the comparison: at four loops ask (lookup) and the direct decision both cost about \XAlfLoopCostD{} TFLOPs per decision with sharing, and ask is more accurate (\XAlfAskLookupD\% against \XAlfLoopD\%, $p=\XAlfLookupVsLoopDp$ over games), whereas charging every sub-question for the whole transcript makes ask cost \XAlfAskLookupCostD. Measured as latency, one decision at a time, the comparisons between loop and ask keep their order, while think falls far behind except on ALFWorld (\Cref{fig:latency}, \Cref{app:latency}). \Cref{fig:phase} maps the most accurate condition at each budget and difficulty. On the rule task Qwen3-1.7B answering the sub-questions in one pass reaches \NCompQwenLargeAsk\% at \NCompQwenLargeAskCost{} TFLOPs, so the gain of a decomposition does not depend on SanSi's decision training.

\end{document}